\documentclass[10pt,twocolumn,letterpaper]{article}

\usepackage[pagenumbers]{cvpr}

\ifdefined\pdfsuppressptexinfo\pdfsuppressptexinfo=-1\relax\fi

\usepackage{amsmath,amssymb,amsfonts,bm}
\usepackage{booktabs}
\usepackage{multirow}
\usepackage{array}
\usepackage{colortbl}
\usepackage{pifont}
\usepackage{xspace}
\usepackage{graphicx}
\makeatletter\@ifpackageloaded{subcaption}{}{\usepackage{subcaption}}\makeatother
\usepackage{placeins}
\usepackage{etoolbox}
\newcommand{\cmark}{\ding{51}}%
\newcommand{\xmark}{\ding{55}}%

\newcommand{\rigsdf}{\texorpdfstring{\textbf{RigSDF}}{RigSDF}\xspace}
\newcommand{\volsmpl}{VolumetricSMPL\xspace}

\definecolor{cvprblue}{rgb}{0.21,0.49,0.74}
\usepackage[pagebackref,breaklinks,colorlinks,hyperfootnotes=false,allcolors=cvprblue]{hyperref}
\hypersetup{pdftitle={RigSDF: Real-Time Signed Distance Fields for Skinned Articulated Rigs},pdfauthor={Hunor Laczkó, Meysam Madadi, Sergio Escalera, Hugo Bertiche Argila, Thabo Beeler}}

\AtEndPreamble{%
  \crefname{figure}{Fig.}{Figs.}\Crefname{figure}{Figure}{Figures}%
  \crefname{equation}{Eq.}{Eqs.}\Crefname{equation}{Equation}{Equations}%
  \crefname{suppsection}{Suppl.~Sec.}{Suppl.~Secs.}\Crefname{suppsection}{Suppl.~Section}{Suppl.~Sections}%
  \crefname{supptable}{Suppl.~Tab.}{Suppl.~Tabs.}\Crefname{supptable}{Suppl.~Table}{Suppl.~Tables}%
  \crefname{suppfigure}{Suppl.~Fig.}{Suppl.~Figs.}\Crefname{suppfigure}{Suppl.~Figure}{Suppl.~Figures}%
  \crefname{suppequation}{Suppl.~Eq.}{Suppl.~Eqs.}\Crefname{suppequation}{Suppl.~Equation}{Suppl.~Equations}%
  \creflabelformat{suppequation}{\textup{(#2#1#3)}}%
}

\title{\rigsdf: Real-Time Signed Distance Fields for Skinned Articulated Rigs}

\author{Hunor Laczkó\\
Universitat Autònoma de Barcelona, Google\\
Spain\\
{\tt\small luni741@gmail.com}
\and
Meysam Madadi\\
Universitat de Barcelona\\
Spain\\
{\tt\small mmadadi@ub.edu}
\and
Sergio Escalera\\
Universitat de Barcelona\\
Spain\\
{\tt\small sescalera@ub.edu}
\and
Hugo Bertiche Argila\\
Google\\
US\\
{\tt\small hbertiche@google.com}
\and
Thabo Beeler\\
Google\\
US\\
{\tt\small tbeeler@google.com}
}

\begin{document}
\twocolumn[{
\renewcommand\twocolumn[1][]{#1}%
\maketitle
\centering
    \captionsetup{type=figure}
    \includegraphics[width=\textwidth]{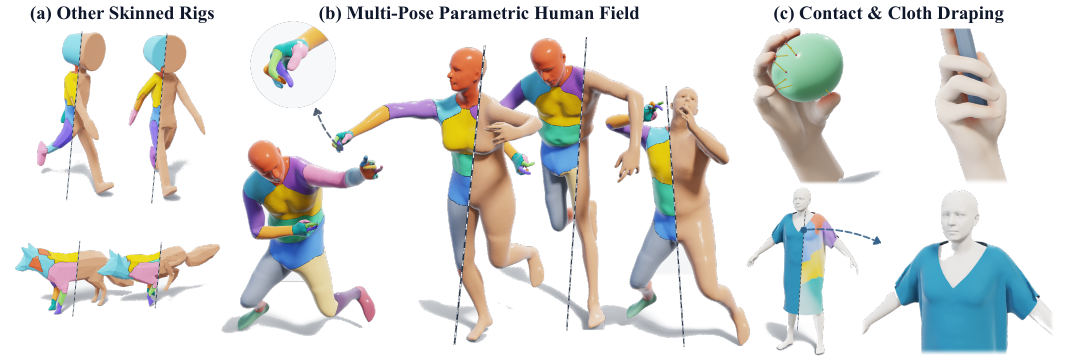}
    \captionof{figure}{\textbf{\rigsdf learns real-time signed distance fields from skinned articulated rigs.} \textbf{(a)} Other skinned rigs: the biped \texttt{CesiumMan} and quadruped \texttt{Fox}, queried without a mesh. \textbf{(b)} Multi-pose parametric human field of our 64-joint \texttt{HR-Body-64} rig with $28$ smoothly blended parts, including $10$ finger groups, trained on synthetic poses without scans or motion-capture sequences as training inputs. \textbf{(c)} Downstream tasks: real-time distances and gradients drive grasping and cloth draping. Dashed diagonals separate part colors from the learned surface; arrows mark insets.}
    \label{fig:teaser}
    \par
}]

\begingroup
  \renewcommand{\thefootnote}{}
  \footnotetext{Project page: \url{https://hunorlaczko.github.io/RigSDF/}}
\endgroup

\begin{abstract}
Articulated characters continually change pose as they interact with one another and their surroundings. To keep these interactions plausible, a system must tell when surfaces meet and how they should move apart. Collision and contact queries need that information quickly. A signed distance field reports both distance to a surface and which side a point lies on, but a skinned rig defines a deforming surface rather than providing these quantities directly. Mesh queries must re-skin it and update a bounding volume hierarchy (BVH) every frame, while learned body fields require motion-capture training data or posed runtime meshes. We present \rigsdf, which learns a real-time signed distance field for a skinned articulated rig using only the rig itself as supervision. We sample training poses within per-joint angle intervals; the posed rig mesh supplies distance labels for each sampled pose, without 3D scans, registrations, or motion capture. At inference, \rigsdf queries the field directly from shape and pose without a mesh or tree rebuild. Pose-dependent weights fold into compact part networks once per pose, and predicted part boxes skip most part evaluations across a 64-joint human body, a biped, and a quadruped. Compared with \volsmpl-28, trained on the same parts and training poses, \rigsdf improves near-surface distance and gradient accuracy. For batched uniform distance queries, it also runs faster than \volsmpl-28 and a GPU BVH. We demonstrate its use in grasping, self-penetration resolution, and cloth draping.
\end{abstract}

\section{Introduction}
\label{sec:intro}

Articulated characters change geometry as their joints move, so applications such as animation, cloth simulation, hand-object manipulation, and pose estimation must repeatedly detect and resolve contact~\cite{santesteban2022snug,karunratanakul2020grasping,hassan2019resolving,fieraru2021remips,muller2024generative}. For these queries, a signed distance gives both the distance to a surface and which side a point lies on; its gradient tells a contact solver how that distance changes as the point moves. A skinned rig~\cite{loper2015smpl,osman2020star,xu2020ghum} specifies the changing surface from shape $\boldsymbol{\beta}$ and pose $\boldsymbol{\theta}$, but obtaining these quantities from its mesh requires spatial queries. A bounding volume hierarchy (BVH)~\cite{gottschalk1996obbtree,macklin2022warp} accelerates such queries, yet the mesh must be skinned and the hierarchy rebuilt or refit as the pose changes. These updates depend on mesh resolution, and robust sign handling around self-intersections can also add query cost.

Neural implicit bodies replace the mesh with a continuous field~\cite{deng2020nasa,mihajlovic2021leap,alldieck2021imghum,chen2021snarf,mihajlovic2022coap,mihajlovic2025volumetricsmpl}, but existing approaches leave three challenges. First, many train on registered scans or motion-capture corpora such as AMASS~\cite{mahmood2019amass} for a specific body model, and such data do not exist for most rigs. Second, contact solvers need accurate off-surface distances and gradients. \volsmpl, for example, signs unsigned distances by thresholding occupancy, which can introduce steps in the predicted field. Third, many neural implicit methods still need the posed mesh or iterative solves at runtime. COAP~\cite{mihajlovic2022coap} and \volsmpl~\cite{mihajlovic2025volumetricsmpl} skin the mesh every frame to encode per-part point clouds~\cite{qi2017pointnet}. Canonical models with forward skinning use iterative root-finding, accelerated by voxel precomputation in Fast-SNARF~\cite{chen2021snarf,chen2023fastsnarf}, and per-character shallow fields~\cite{akar2024shallow} omit shape conditioning and cross-joint effects.

In order to address previous limitations, we introduce \rigsdf, an articulated signed distance field conditioned directly on a skinned rig's shape and pose, with no posed mesh or BVH required at runtime (\cref{fig:teaser}). Building on bone-local implicit fields~\cite{deng2020nasa,corona2022lisa} and weight modulation~\cite{mihajlovic2025volumetricsmpl}, it learns from poses generated by the rig and provides efficient, accurate distances for collision and contact. Our contributions are:
\begin{itemize}\setlength{\itemsep}{0pt}\setlength{\parskip}{0pt}\setlength{\topsep}{1pt}
    \item \textbf{Skinned rigs, no mesh at inference:} we present a shared architecture and training pipeline that turns a skinned rig into a field queried directly from shape and pose. We demonstrate it on a 64-joint human body, a biped, and a quadruped (\cref{sec:method,sec:exp_other_rigs}).
    \item \textbf{Trained from the rig alone:} we generate all supervision from the rig asset by sampling poses within per-joint angle intervals and labeling them against the posed mesh, without 3D scans or motion-capture corpora. The intervals keep sampled poses plausible while generalizing beyond them to real CMU~\cite{cmu_mocap} and GRAB~\cite{taheri2020grab} poses (\cref{sec:method_compilation,sec:exp_sota_geometry}).
    \item \textbf{Efficient and accurate collision and contact:} query cost is independent of triangle count, and per-pose setup is $4.4\times$ faster than \volsmpl-28. Setup plus $100\text{K}$ queries runs at $514$ poses per second for single poses, while multi-pose batching reaches $9{,}261$ poses per second for $32$-pose batches with $10\text{K}$ queries per pose. Across the test poses, \rigsdf cuts near-surface distance error by $3.8\times$ and gradient angle error by $6.3\times$ over \volsmpl-28 on model-specific active-box world probes (\cref{tab:main_sota_comparison,tab:main_runtime_perf,sec:suppl_metric_definitions}).
\end{itemize}

\begin{figure*}[t]
  \centering
  \includegraphics[width=\textwidth]{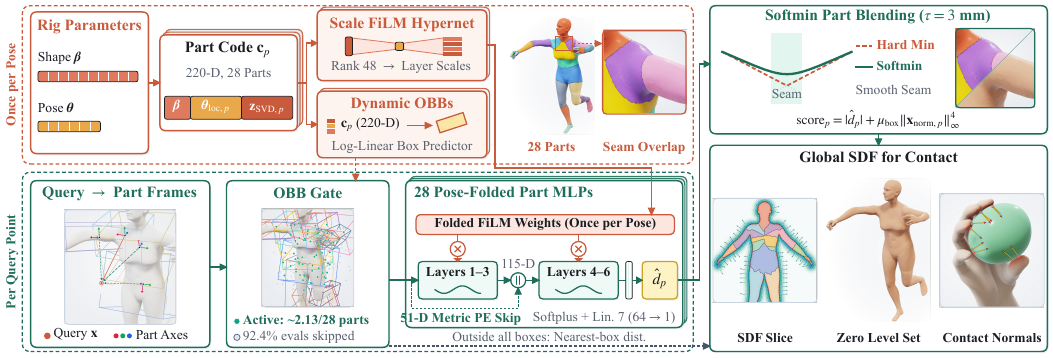}
  \caption{\textbf{\rigsdf folds pose conditioning once per pose and evaluates only active part networks per query.} \emph{Once per Pose, top:} shape and pose $(\boldsymbol{\beta}, \boldsymbol{\theta})$ form per-part codes $\mathbf{c}_p$ with SVD corrective features that predict per-part boxes and Scale FiLM modulation factors folded into each part network's weights. \emph{Per Query Point, bottom:} points outside all boxes skip every part network and return the distance to the nearest box; points inside evaluate only the active parts and blend them with softmin weights.}
  \label{fig:method_pipeline}
\end{figure*}

\section{Related work}
\label{sec:related_work}

\noindent\textbf{Skinned Rigs and Mesh Queries.}
Parametric rigs provide the shape and pose inputs for articulated surfaces, while mesh-query pipelines must update geometric structures as poses change.
SMPL~\cite{loper2015smpl}, STAR~\cite{osman2020star}, SMPL-X~\cite{pavlakos2019expressive}, GHUM~\cite{xu2020ghum}, and hand, face, skeletal, and animal rigs~\cite{romero2017embodied,li2017learning,keller2023skel,park2025atlas,zuffi2017smal} define a surface from shape $\boldsymbol{\beta}$ and pose $\boldsymbol{\theta}$ via skinning and blendshapes, giving the inputs \rigsdf trains from. Using these surfaces for collision queries involves re-skinning the mesh and updating a BVH as poses change~\cite{gottschalk1996obbtree,macklin2022warp}, whereas \rigsdf avoids these per-frame mesh and BVH updates.

\noindent\textbf{Articulated Neural Fields.}
Prior neural fields differ in how they represent articulation, obtain supervision, and answer queries away from the surface.
Neural implicit shapes~\cite{park2019deepsdf,mescheder2019occupancy} extend to articulated bodies with directly conditioned SDFs such as imGHUM~\cite{alldieck2021imghum}, canonical fields with backward skinning~\cite{saito2021scanimate,mihajlovic2021leap} or iterative root-finding~\cite{chen2021snarf,chen2023fastsnarf}, and bone-local volumes~\cite{deng2020nasa,karunratanakul2021halo,corona2022lisa}. Several need no mesh at query time~\cite{deng2020nasa,karunratanakul2021halo,corona2022lisa,alldieck2021imghum}, but train on captured human data rather than synthetic poses from a rig alone. NASA~\cite{deng2020nasa} is closest to our conditioning: each part sees a learned full-pose projection, but fits occupancy per subject on AMASS~\cite{mahmood2019amass}. Our projection instead comes from the rig's corrective operator and is shared across shapes; each part uses it to predict metric distances. LISA~\cite{corona2022lisa}, closest to our blending, combines per-bone hand SDFs with predicted skinning weights and is trained on hand scans and images. COAP~\cite{mihajlovic2022coap} and \volsmpl~\cite{mihajlovic2025volumetricsmpl} enable fast part-local collision queries and accurate zero-level surfaces on SMPL-family bodies by conditioning bone-local networks on PointNet~\cite{qi2017pointnet} features of the posed mesh. COAP predicts occupancy whose gradients can saturate away from the surface; \volsmpl assigns the sign of an unsigned distance using an occupancy threshold, and its published SMPL model treats each hand as one part. Unlike these mesh-conditioned methods, \rigsdf predicts signed distances directly from rig shape and pose parameters as conditioning inputs.

\noindent\textbf{Per-Character and Robot Distance Fields.}
Character colliders and robot fields offer alternatives to articulated neural fields, but differ in what motion and deformation their representations capture.
Graphics methods use blended bone-attached implicit surfaces~\cite{vaillant2013implicit,gourmel2013gradient,vaillant2014robust}, sphere-meshes~\cite{thiery2013spheremeshes,tkach2016spheremeshes}, or adaptive distance grids~\cite{frisken2000adaptively}. Deformable-body contact methods update distance fields under volumetric deformation~\cite{fisher2001deformed} or query rest-space level sets through a deforming elasticity lattice~\cite{mcadams2011efficient}, while local optimization supports robust SDF contact queries~\cite{macklin2020local}. Robot distance fields~\cite{koptev2023neural,li2024rdf,liu2022redsdf} also train from a kinematic model within joint limits~\cite{li2024cdf,chen2025cspacesdf}, but their links are rigid and have no skinning or correctives. Akar et al.~\cite{akar2024shallow} are closest in spirit to \rigsdf: they train per-joint shallow SDFs for a fixed-shape character using single-joint deformations. Their method stitches closed sub-regions with a learned boundary classifier and finite-difference gradients. By contrast, \rigsdf learns shape- and pose-conditioned distances from the rig's open surface patches across full-body poses, uses global pose correctives, and combines local predictions with a softmin and analytical gradients without a posed mesh at inference.

\begin{table*}[t]
\centering
\caption{\textbf{\rigsdf is far more accurate off the surface and in spatial gradients than \volsmpl-28 on $1{,}000$ CMU test poses~\cite{cmu_mocap}.} Surface metrics use $256^3$ Marching Cubes meshes; near-surface distances use each model's stratified in-box pool and gradient metrics its active-box world probes. Eikonal measures deviation from unit gradient norm, Col.\ F1 measures collision detection, and Depen.\ reports interior points resolved along $\nabla_{\mathbf{x}} d$; metric definitions appear in \cref{sec:suppl_metric_definitions}. \textbf{Bold}: best; \underline{underlined}: 2nd.}
\label{tab:main_sota_comparison}
\footnotesize
\setlength{\tabcolsep}{0pt}
\renewcommand{\arraystretch}{1.0}
\begin{tabular*}{\textwidth}{@{\extracolsep{\fill}}lccccccccccc@{}}
\toprule
 & & & \multicolumn{2}{c}{\textbf{Surface}} & \multicolumn{5}{c}{\textbf{Distance field}} & \multicolumn{2}{c}{\textbf{Contact}} \\
\cmidrule(lr){4-5}\cmidrule(lr){6-10}\cmidrule(l){11-12}
\textbf{Method} & \textbf{Params} & \textbf{Mesh-free} & \textbf{CD} $\downarrow$ & \textbf{F1@1mm} $\uparrow$ & \textbf{Near-MAE} $\downarrow$ & \textbf{Near P95} $\downarrow$ & \textbf{Eikonal} $\downarrow$ & \textbf{Grad.} $\downarrow$ & \textbf{Seam gap} $\downarrow$ & \textbf{Depen.} $\uparrow$ & \textbf{Col.\ F1} $\uparrow$ \\
 & & & (mm) & (\%) & (mm) & (mm) & & angle ($^\circ$) & (mm) & (\%) & \\
\midrule
Monolithic MLP ($W{=}64$) & $0.07\text{M}$ & \cmark & $7.252$ & $19.3$ & $7.973$ & $28.39$ & $0.497$ & $20.76$ & n/a & $52.9$ & $0.754$ \\
Monolithic MLP ($W{=}381$) & $0.90\text{M}$ & \cmark & $5.065$ & $22.4$ & $5.367$ & $17.25$ & $0.435$ & $\underline{16.37}$ & n/a & $56.2$ & $0.775$ \\
\volsmpl-28~\cite{mihajlovic2025volumetricsmpl} & $3.96\text{M}$ & \xmark & $\underline{0.549}$ & $\underline{88.8}$ & $\underline{1.952}$ & $\underline{5.71}$ & $\underline{0.415}$ & $40.07$ & $\underline{4.44}$ & $\underline{73.7}$ & $\underline{0.940}$ \\
\midrule
\rowcolor{gray!12}\textbf{\rigsdf (Ours)} & $1.58\text{M}$ & \cmark & $\mathbf{0.508}$ & $\mathbf{90.7}$ & $\mathbf{0.517}$ & $\mathbf{1.44}$ & $\mathbf{0.116}$ & $\mathbf{6.35}$ & $\mathbf{0.78}$ & $\mathbf{95.0}$ & $\mathbf{0.943}$ \\
\bottomrule
\end{tabular*}
\end{table*}

\noindent\textbf{Conditioning and Part Bounds.}
Conditional neural fields and part bounds are relevant because they determine how shape and pose enter a query and which local networks must be evaluated.
Coordinate MLPs rely on sinusoidal positional encodings~\cite{mildenhall2020nerf}, Eikonal regularization~\cite{gropp2020implicit}, and FiLM or hypernetwork modulation~\cite{perez2018film,chan2021pigan,ha2017hypernetworks,wang2021metaavatar} to represent conditional fields. \volsmpl reports that FiLM and hypernetworks were unsuitable because each body part is only weakly supervised, leading to unstable training~\cite{mihajlovic2025volumetricsmpl}, whereas \rigsdf supervises each part directly on its own labels. StyleGAN2 folds style modulation into convolution weights~\cite{karras2020analyzing}, while \volsmpl adapts ResFields to generate shape- and pose-conditioned decoder weights~\cite{mihajlovic2024resfields,mihajlovic2025volumetricsmpl}. Gaussian avatars evaluate local pose MLPs once per pose to predict coefficients for learned attribute bases~\cite{zhan2025mmlphuman}, and prune local blendshapes for mobile deployment~\cite{zhan2026pruned}. Finally, \volsmpl returns an analytic distance outside its part boxes but recomputes the boxes from posed vertices, whereas \rigsdf predicts them in closed form from shape and pose.

\noindent\textbf{Contact with Articulated Bodies.}
Contact applications need useful body distances and gradients.
Contact modeling spans scene interaction~\cite{hassan2019resolving,zhang2020place,tripathi2023ipman}, human-object and hand-object reconstruction~\cite{zhang2020perceiving,cseke2025pico,karunratanakul2020grasping,chen2023gsdf}, dense contact estimation~\cite{tripathi2023deco}, multi-person and self-contact fitting~\cite{fieraru2021remips,muller2024generative,bogo2016smplify,muller2021tuch}, and garment simulation~\cite{santesteban2022snug,grigorev2023hood,grigorev2024contourcraft}. Collision solvers in these applications use coarse body proxies, posed-mesh queries, or task-specific fields, whereas \rigsdf supplies body distances and gradients from shape and pose.

\section{Method}
\label{sec:method}

\subsection{Overview}
\label{sec:method_overview}

A rig combines a skeleton with skinning weights and any corrective rules that deform its surface as joints move and shape changes. Following bone-local part-field designs~\cite{deng2020nasa,mihajlovic2022coap}, \rigsdf attaches compact neural fields to overlapping regions of the skeleton; together, they provide signed-distance predictions and spatial gradients for collision and contact. The representation takes the rig's shape and pose directly, without constructing a posed mesh at inference (\cref{fig:method_pipeline}).

Offline training samples shapes and poses from the rig and obtains distance labels from its posed surface. For each inference pose, the method computes local frames and bounding boxes and folds the pose-conditioned network weights once. For a spatial query $\mathbf{x}$ and an active part $p$, the query is expressed relative to the part box in its bone frame as
\begin{equation}
    \mathbf{x}_{\text{local},p} = \mathbf{R}_p^\top(\mathbf{x} - \mathbf{t}_p) - \mathbf{o}_p.
\end{equation}
Here $\mathbf{R}_p$ and $\mathbf{t}_p$ define the bone frame and $\mathbf{o}_p$ is the box center in that frame. Each active part network predicts a distance from an encoding of these local coordinates and the normalized box coordinates, conditioned on shape and pose. The active predictions are blended; points outside every box instead receive the distance to the nearest box. The following subsections explain conditioning, spatial queries, blending, and training.

\subsection{Conditioning directly on shape and pose}
\label{sec:method_conditioning}

In order to predict $d(\mathbf{x};\boldsymbol{\beta},\boldsymbol{\theta})$ directly from the rig without constructing a posed mesh, we use $P$ overlapping bone-aligned parts, $28$ on \texttt{HR-Body-64} including ten finger groups. Each part's code captures its shape, local joint motion, and soft-tissue response to distant joints, and the field uses a negative-inside sign convention.

\noindent\textbf{Shape and pose conditioning per part.}
Shape blendshapes describe identity-dependent changes through $\boldsymbol{\beta} \in \mathbb{R}^{100}$. Pose-corrective blendshapes provide an additional set of deformations driven by joint rotations, such as the bulging of the biceps when the forearm twists. These correctives can affect a part even when a distant joint rotates, but feeding every joint rotation to every part injects spurious correlations from uncoupled limbs. Each part $p$ follows its bone frame $\mathbf{A}_p = [\mathbf{R}_p \mid \mathbf{t}_p]$ and receives $\boldsymbol{\beta}$ together with the continuous 6D rotations~\cite{zhou2019continuity} of up to four local joints, namely its bone and highest-weight neighbors, zero-padded to $24\text{-D}$. Rather than learning sparse vertex subsets during body-model fitting~\cite{osman2020star}, we restrict the rig's pose-corrective operator $\mathbf{P}$ to the part's surface patch and use SVD to find its $k{=}96$ principal corrective directions. At runtime, projecting the stacked non-root rotation residuals $\mathbf{R}_j - \mathbf{I}$ onto this part-specific subspace gives $\mathbf{z}_{\text{SVD},p}$. The complete part code is
\begin{equation}
    \mathbf{c}_p = \big[ \boldsymbol{\beta} \,\big\|\, \operatorname{rot6d}(\boldsymbol{\theta}_{\text{local}, p}) \,\big\|\, \mathbf{z}_{\text{SVD},p} \big] \in \mathbb{R}^{220}.
    \label{eq:conditioning_vector}
\end{equation}
In short, $\mathbf{c}_p$ captures identity shape, local joint bending, and cross-joint soft-tissue bulging directly from $(\boldsymbol{\beta}, \boldsymbol{\theta})$ without posing the mesh; the shape and pose-corrective blocks are omitted on rigs without blendshapes.

\noindent\textbf{Folding pose weights once per pose.}
The code $\mathbf{c}_p$ depends on shape and pose but is constant across query points in a pose. A Scale FiLM network maps it to multiplicative factors for each hidden layer~\cite{perez2018film}. These factors are folded into the layer weights and biases once during pose setup~\cite{karras2020analyzing}, so each spatial query runs an ordinary MLP without recomputing the conditioning. For a fixed part at the current shape and pose, let $\boldsymbol{\gamma}_{\ell}$ denote the predicted modulation and $\mathbf{W}_{\ell},\mathbf{b}_{\ell}$ the learned weights and biases of layer $\ell$. Folding gives
\begin{equation}
\begin{aligned}
\widetilde{\mathbf{W}}_{\ell}
    &= \operatorname{diag}(\mathbf{1}+\boldsymbol{\gamma}_{\ell})\mathbf{W}_{\ell}, \\
\widetilde{\mathbf{b}}_{\ell}
    &= (\mathbf{1}+\boldsymbol{\gamma}_{\ell})\odot\mathbf{b}_{\ell}.
\end{aligned}
\label{eq:main_folded_weights}
\end{equation}
Further architecture details are given in the supplement.

\begin{table*}[t]
\centering
\caption{\textbf{\rigsdf has the fastest per-pose setup and highest query throughput in the tabulated workloads on \texttt{HR-Body-64}, with query cost independent of triangle count.} Medians of distance-only queries on one H100 GPU with \texttt{bfloat16} neural queries for per-pose setup, static $1\text{M}$-point uniform bounding-box and near-surface shell throughput, dynamic setup plus $100\text{K}$ uniform queries per pose across $10$ poses, and setup plus $10\text{K}$ queries on a $1.02\text{M}$-face subdivided mesh. \volsmpl-28 uses our folding and evaluation kernels. \textbf{Bold}: best; \underline{underlined}: 2nd.}
\label{tab:main_runtime_perf}\label{tab:bvh_speed}
\footnotesize
\setlength{\tabcolsep}{0pt}
\renewcommand{\arraystretch}{1.0}
\begin{tabular*}{\textwidth}{@{\extracolsep{\fill}}lccccc@{}}
\toprule
\textbf{Method} & \textbf{Prep (ms)} $\downarrow$ & \textbf{1M Uniform (Mpts/s)} $\uparrow$ & \textbf{1M Shell (Mpts/s)} $\uparrow$ & \textbf{Dyn.\ 100K Unif.\ (poses/s)} $\uparrow$ & \textbf{1.02M-F, 10K (ms)} $\downarrow$ \\
\midrule
Warp-BVH (rebuild)~\cite{macklin2022warp} & $2.119$ & $47.4$ & $22.2$ & $188$ & $18.66$ \\
Warp-BVH (refit)~\cite{macklin2022warp} & $\underline{1.199}$ & $27.7$ & $12.4$ & $160$ & \text{n/a} \\
\volsmpl-28~\cite{mihajlovic2025volumetricsmpl} & $3.981$ & $\underline{167.7}$ & $\underline{39.4}$ & $\underline{193}$ & $\underline{4.69}$ \\
\midrule
\rowcolor{gray!12}\textbf{\rigsdf (Ours)} & $\mathbf{0.901}$ & $\mathbf{205.3}$ & $\mathbf{44.3}$ & $\mathbf{514}$ & $\mathbf{1.77}$ \\
\bottomrule
\end{tabular*}
\end{table*}

\subsection{Local frames and adaptive part boxes}
\label{sec:method_frames_boxes}

\noindent\textbf{Skipping inactive parts with per-pose boxes.}
To avoid evaluating every part network at every query, pose-specific boxes identify which local predictions are needed. Given the shape-dependent rest skeleton, forward kinematics computes each bone frame from the joint rotations without skinning the posed mesh. For each part, a pose-conditioned predictor gives the box half-extents from $\mathbf{c}_p$; it is fitted offline with an asymmetric least-squares objective that favors coverage~\cite{newey1987asymmetric} (\cref{sec:suppl_expectile_als_derivation}). Expressing a query relative to the box center in the part frame and scaling by these half-extents gives normalized box coordinates $\mathbf{x}_{\text{norm},p}$. The active set $\mathcal{A}(\mathbf{x}) = \{p : \|\mathbf{x}_{\text{norm},p}\|_\infty \le 1\}$ contains the parts whose boxes contain the query, so only their networks are evaluated, following prior box-based culling~\cite{gottschalk1996obbtree}. The predicted boxes cover nearly all sampled surface vertices, with some uncovered cases; the fit and coverage measurements are detailed in the supplement.

\noindent\textbf{Keeping spatial resolution uniform across part sizes.}
Fourier features use physical part-frame coordinates rather than box-scaled coordinates, giving a wavelength the same physical size for a finger and the torso. The normalized coordinates $\mathbf{x}_{\text{norm},p}$ still locate the query relative to the box walls. The encoding and frequency settings are given in the supplement (\cref{eq:suppl_metric_pe,sec:suppl_boxrim_film_pe})~\cite{mildenhall2020nerf,tancik2020fourier}.

\subsection{Blending local fields for contact}
\label{sec:method_reduction}\label{sec:method_blending}

\noindent\textbf{Blending predictions across part boxes.}
For contact, a hard minimum across parts creates gradient creases along part seams and can select a neighboring part near its box wall where its MLP extrapolates. To downweight parts near box walls, we score each active part with a quartic rim penalty ($\mu_{\text{box}} = 0.02\text{\,m}$):
\begin{equation}
    \text{score}_p(\mathbf{x}) = |\hat{d}_p(\mathbf{x})| + \mu_{\text{box}}\,\|\mathbf{x}_{\text{norm},p}\|_\infty^4.
    \label{eq:part_score}
\end{equation}
We then form a softmin-weighted blend of the active part predictions ($\tau = 3\text{\,mm}$):
\begin{equation}
    d(\mathbf{x}) = \sum_{p \in \mathcal{A}(\mathbf{x})} \frac{\exp\!\left(-\text{score}_p(\mathbf{x}) / \tau\right)}{\sum_{j \in \mathcal{A}(\mathbf{x})} \exp\!\left(-\text{score}_j(\mathbf{x}) / \tau\right)}\,\hat{d}_p(\mathbf{x}).
    \label{eq:softmin_reduction}
\end{equation}
The score uses each part's distance magnitude and box-rim position to set its relative weight; the blend averages the original signed predictions, not their magnitudes. The quartic rim penalty rises to $20\text{\,mm}$ at a part's box walls, downweighting predictions near the rim. Outside all boxes, queries return the nearest-box distance $\min_p d_{\text{OBB},p}$ as a geometric proxy~\cite{mihajlovic2025volumetricsmpl} rather than a learned body distance; it lower-bounds clearance if the box union contains the body.

\begin{table*}[t]
\centering
\caption{\textbf{Controlled architectural ablations on \texttt{HR-Body-64} across $1{,}000$ CMU test poses.} Part decomposition, rank-$96$ pose-blendshape SVD, metric Fourier encoding, dynamic boxes, and network depth each improve surface and near-surface accuracy, while Scale FiLM has similar field accuracy to full affine FiLM with fewer parameters (\cref{tab:v2_ablations_5m}). \textbf{Bold}: best; \underline{underlined}: 2nd.}
\label{tab:main_ablations}\label{tab:ablations}
\footnotesize
\setlength{\tabcolsep}{0pt}
\renewcommand{\arraystretch}{1.0}
\begin{tabular*}{\textwidth}{@{\extracolsep{\fill}}lcccccc@{}}
\toprule
\textbf{Ablated Component / Controlled Variant} & \textbf{Params} & \textbf{CD (mm)} $\downarrow$ & \textbf{HD95 (mm)} $\downarrow$ & \textbf{Near-MAE (mm)} $\downarrow$ & \textbf{Col.\ F1} $\uparrow$ & \textbf{Depen.\ (\%)} $\uparrow$ \\
\midrule
\rowcolor{gray!12}\textbf{Full \rigsdf (Ours, $P{=}28, W{=}64, L{=}7$)} & $1.58\text{M}$ & $\mathbf{0.508}$ & $\mathbf{1.742}$ & $\mathbf{0.517}$ & $\mathbf{0.943}$ & $\mathbf{95.0}$ \\
\midrule
w/o Part Decomposition (Monolithic $P{=}1, W{=}381$) & $0.90\text{M}$ & $5.065$ & $20.271$ & $5.367$ & $0.775$ & $56.2$ \\
Full Affine FiLM ($\boldsymbol{\gamma},\boldsymbol{\delta}$) & $2.10\text{M}$ & $\underline{0.517}$ & $\underline{1.802}$ & $\underline{0.518}$ & $\mathbf{0.943}$ & $94.5$ \\
w/o Pose-Blendshape SVD (Local Rotations Only, $k{=}0$) & $1.45\text{M}$ & $0.584$ & $2.251$ & $0.754$ & $0.940$ & $92.1$ \\
Uncompressed Global 63-Joint Pose (No SVD) & $1.93\text{M}$ & $0.545$ & $1.893$ & $0.534$ & $\underline{0.942}$ & $\underline{94.7}$ \\
w/o Fourier PE (Raw Coordinates Only) & $1.41\text{M}$ & $0.547$ & $1.845$ & $0.576$ & $0.940$ & $\underline{94.7}$ \\
Box-Normalized Fourier PE (Instead of $\lambda_0{=}1.0\text{ m}$ Metric PE) & $1.58\text{M}$ & $0.579$ & $1.974$ & $0.586$ & $0.938$ & $93.4$ \\
Static Pose-Union OBBs (Instead of Dynamic OBBs) & $1.58\text{M}$ & $0.857$ & $4.399$ & $0.539$ & $0.928$ & $91.3$ \\
Shallow MLP Trunk ($L{=}4$ Instead of $L{=}7$) & $0.97\text{M}$ & $0.685$ & $2.691$ & $0.629$ & $0.934$ & $91.8$ \\
\bottomrule
\end{tabular*}
\end{table*}

\subsection{Training from the rig alone}
\label{sec:method_compilation}

\noindent\textbf{Sampling training poses and labels from the rig alone.}
Training uses synthetic poses and signed-distance labels generated from the rig, without 3D scans or motion-capture sequences as training poses. The method needs only per-axis Euler bounds $[\boldsymbol{\theta}_{\min}, \boldsymbol{\theta}_{\max}]$ for each joint, with no inter-joint correlations; these may come from anatomical limits, artist-defined ranges, or motion statistics. For convenience, the primary human rig's body-joint bounds come from CMU~\cite{cmu_mocap} motion statistics, while its finger bounds come from hand-articulation statistics. These bounds specify allowed angles, not training pose sequences: we sample synthetic poses within them, and the field generalizes beyond them (\cref{sec:exp_sota_geometry}). Offline, we sample shapes and poses, discard self-intersecting draws, and pose a sealed copy of the rig mesh. For each query point, we compute part $p$'s unsigned distance magnitude $r_p$ to the closest point on its surface patch $F_p$. We assign an initial inside/outside sign from the full-body signed distance to the sealed body mesh, using generalized winding numbers~\cite{jacobson2013robust,barill2018fast}; these initial signs and part-wise distance magnitudes are used to construct the training labels. The exact point strata and per-step sample counts are given in the supplement.

Parts train independently on their own labels with a clamped $L_1$ loss and a small Eikonal term~\cite{gropp2020implicit}. Queries sample near each part's surface, near neighboring surface patches, and within the box, constraining the field both near and away from the surface. The Eikonal term encourages spatial gradients with norm close to one.

\section{Experiments}
\label{sec:experiments}

\subsection{Setup and baselines}
\label{sec:exp_setup}

\noindent\textbf{Rigs and Training Data.}
The primary human rig has $64$ joints, $63.5\text{K}$ faces, linear blend skinning weights, $100$ shape blendshapes, $567$ pose correctives, and $28$ parts, with a parametric interface similar to those of SMPL-family models~\cite{loper2015smpl,pavlakos2019expressive}. We also evaluate the standard glTF rigs \texttt{CesiumMan} and \texttt{Fox} from the Khronos glTF sample assets~\cite{khronos_gltf_samples} in \cref{sec:exp_other_rigs}. All human models train on the same $4\text{M}$ synthetic poses sampled within the per-joint angle intervals of \cref{sec:method_compilation}. Three test suites, none seen during training, probe complementary forms of generalization: $1{,}000$ CMU test poses~\cite{cmu_mocap} with finger poses from a separate capture source span core, athletic, and extreme regimes, including $269$ poses beyond at least one training joint interval; $100$ whole-body manipulation poses retargeted from GRAB~\cite{taheri2020grab} test native bimanual finger articulation; and $100$ synthetic out-of-distribution (OOD) poses sampled beyond the training intervals stress-test extrapolation.

\noindent\textbf{Baselines.}
Our primary learned baseline is \volsmpl~\cite{mihajlovic2025volumetricsmpl}, which outperforms earlier occupancy fields such as LEAP~\cite{mihajlovic2021leap} and COAP~\cite{mihajlovic2022coap}. As its training code is not public, we reimplement it on our parts and poses as \volsmpl-28, alongside two monolithic full-body MLPs that test whether a single global network can represent the full body (\cref{tab:main_sota_comparison}). For mesh queries, we compare against NVIDIA Warp~\cite{macklin2022warp} GPU BVHs using the same inside/outside sign test as training labels (\cref{sec:method_compilation}), rebuilt or refitted per pose.

\noindent\textbf{Metrics.}
The metric groups assess different aspects of the field and its use. Marching Cubes surface accuracy is measured by Chamfer distance (CD), \texttt{F1@1mm}, and tail Hausdorff distance (HD95). Within $50\text{\,mm}$ of the surface inside active part boxes, the mean and 95th percentile of absolute distance error (Near-MAE and Near P95) measure depth and clearance accuracy. Gradient angle and Eikonal error measure correction direction and distance-like scaling, while seam gap measures agreement between neighboring parts. Collision F1 (\texttt{Col.\ F1}) and iterative gradient depenetration assess contact outcomes.

\subsection{Field quality for contact}
\label{sec:exp_sota_geometry}

\begin{figure}[t]
  \centering
  \includegraphics[width=\columnwidth]{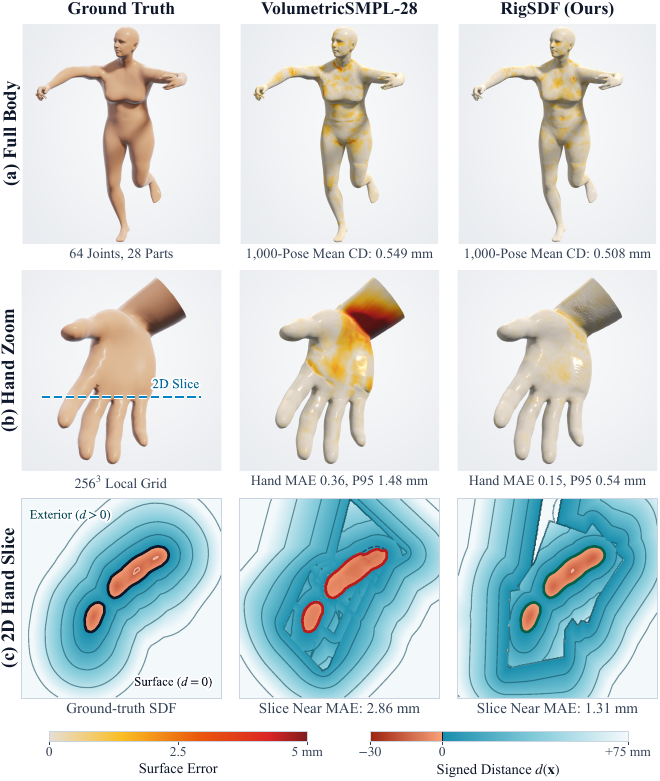}
  \caption{\textbf{\rigsdf preserves smooth off-surface level sets and outward gradients where \volsmpl-28 exhibits threshold steps.} We compare Ground Truth, \volsmpl-28, and \rigsdf on \texttt{HR-Body-64} for \textbf{(a)} full-body surface error ($1{,}000$-pose mean CD) and \textbf{(b)} a local $256^3$ right-hand reconstruction. \textbf{(c)} On the blue slice plane in (b), \rigsdf cuts slice Near-MAE from $2.86$ to $1.31\text{\,mm}$ and gradient error from $37.9^\circ$ to $6.3^\circ$.}
  \label{fig:volsmpl_comparison}
\end{figure}

\noindent\textbf{Off-Surface Distances and Gradients.}
Matching a reconstructed zero set does not determine whether a field is useful for contact. Solvers query points away from the surface: distance estimates penetration depth or clearance, while the spatial gradient guides the correction. Fields can therefore reconstruct similar surfaces yet behave differently during depenetration. We evaluate surface geometry, off-surface values and gradients, and contact queries as separate requirements.

The comparison shows substantially better off-surface distances and gradients for \rigsdf (\cref{tab:main_sota_comparison}, \cref{fig:volsmpl_comparison}c), despite similar surface metrics. Across the CMU suite, \rigsdf cuts near-surface mean distance error by $3.8\times$ and mean gradient angle error by $6.3\times$ on world probes using each model's active-box mask; seam gap falls by $5.7\times$ (\cref{tab:main_sota_comparison,sec:suppl_metric_definitions}). The full-world View~A protocol gives $3.29\times$ and $4.49\times$ lower errors. Gradient depenetration resolves $95.0\%$ of interior points vs.\ $73.7\%$ for \volsmpl-28.

\noindent\textbf{Surfaces and Out-of-Interval Generalization.}
On the zero level set, \rigsdf matches or slightly improves surface Chamfer distance and \texttt{F1@1mm} over \volsmpl-28 while using less than half the learned parameters (\cref{tab:main_sota_comparison}). Across the $269$ out-of-interval CMU poses, the bimanual GRAB manipulation poses, and the synthetic OOD poses, \rigsdf maintains sub-millimeter near-surface error, three to four times lower than \volsmpl-28, with five to seven times lower gradient angle error on GRAB and the synthetic poses (\cref{tab:grab_test100,tab:ood_random_test100}).

\subsection{Efficiency for collision queries}
\label{sec:exp_throughput_scaling}

\begin{figure}[t]
  \centering
  \includegraphics[width=\columnwidth]{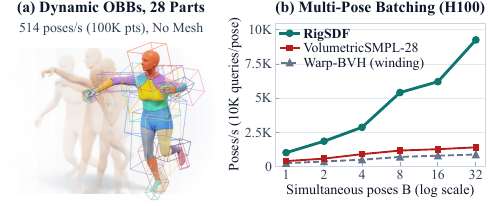}
  \caption{\textbf{Predicted per-pose part boxes and batched weight folding enable high-throughput multi-pose queries.} \textbf{(a)} Twenty-eight dynamic oriented bounding boxes predicted from $(\boldsymbol{\beta},\boldsymbol{\theta})$ enclose the parts of \texttt{HR-Body-64}. \textbf{(b)} On H100 across pre-staged batches of $B \in \{1,\dots,32\}$ poses with $10\text{K}$ uniform queries per pose, batched folding scales \rigsdf from $1{,}012$ to $9{,}261\text{\,poses/s}$, outperforming \volsmpl-28 by $6.6\times$ and \texttt{Warp-BVH} by $10.5\times$.}
  \label{fig:bvh_speed_scaling}
\end{figure}

\noindent\textbf{Batched Poses and Per-Pose Setup.}
On H100 with \texttt{bfloat16} neural inference, pose setup computes bone frames, predicts boxes, and folds network weights in $0.901\text{\,ms}$ per pose. This preparation is done once for a pose, separately from the work repeated for its queries, and avoids the mesh skinning and PointNet encoding used by mesh-conditioned methods. Pre-staged batches amortize preparation across poses, as in the batched uniform-query workload in \cref{fig:bvh_speed_scaling}b.

\begin{figure}[t]
  \centering
  \includegraphics[width=\columnwidth]{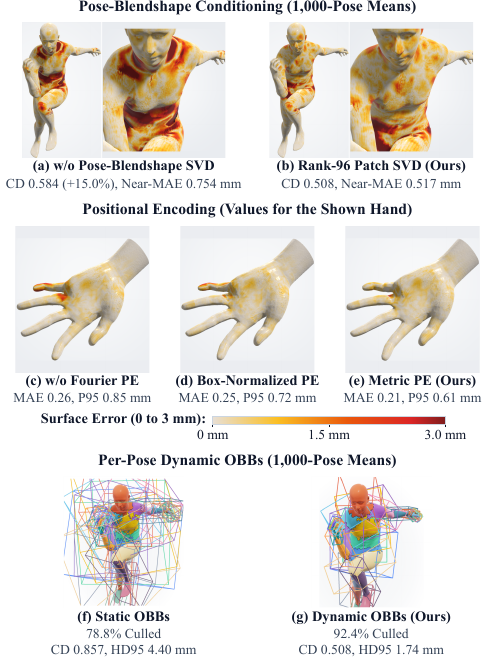}
  \caption{\textbf{Each architectural component prevents a distinct geometric artifact on \texttt{HR-Body-64}.} Omitting pose-blendshape SVD \textbf{(a)} leaves shoulder and torso errors on a crouching pose that rank-$96$ patch SVD \textbf{(b)} removes. On an articulated left hand, omitting Fourier features \textbf{(c)} or using box-normalized encoding \textbf{(d)} gives higher local surface error than metric Fourier encoding \textbf{(e)}. Static pose-union boxes \textbf{(f)} inflate box volume and tail error relative to predicted dynamic boxes \textbf{(g)}.}
  \label{fig:ablation_metamorphosis}
\end{figure}

\noindent\textbf{Query Throughput and Mesh Resolution.}
For distance-only queries, the learned methods use the same fused kernels. Near-surface shell queries represent the contact workload, where \rigsdf reaches $44.3\text{\,Mpts/s}$ on $1\text{M}$ queries (\cref{tab:main_runtime_perf}). Uniform-box queries instead emphasize broad-phase culling: most lie outside the part boxes and use the nearest-box fallback. Batched multi-pose queries scale from $1{,}012$ poses/s at $B{=}1$ ($2.5\times$ over \volsmpl-28 and $4.2\times$ over \texttt{Warp-BVH}) to $9{,}261$ poses/s at $B{=}32$ ($6.6\times$ and $10.5\times$). Since field queries do not traverse surface triangles, neural query cost does not increase with triangle count (\cref{tab:perf_dynamic_scaling}).

\subsection{Ablations}
\label{sec:exp_ablations}

\begin{figure}[t]
  \centering
  \includegraphics[width=\columnwidth]{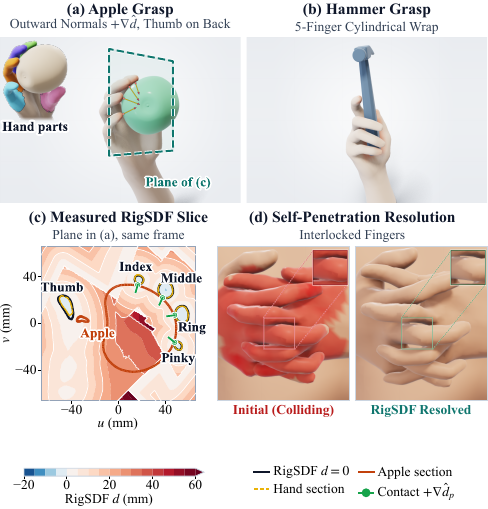}
  \caption{\textbf{Direct optimization over \rigsdf distances and gradients drives dexterous grasping and self-penetration resolution.} A compliant controller closes the right hand onto \textbf{(a)} \emph{Apple}, with outward normal arrows $+\nabla_{\mathbf{x}} d$ on the contacting finger pads, and \textbf{(b)} \emph{Hammer}. \textbf{(c)} A measured 2D \rigsdf slice through (a) shows smooth $10\text{\,mm}$ near-surface isolines and green contact normals around the contacting digits. \textbf{(d)} Per-part field queries resolve interlocked-finger self-penetration (\cref{fig:supp_selfpen_gt_bvh}).}
  \label{fig:hoi_contact}
\end{figure}

Figure~\ref{fig:hoi_contact} previews the grasping and self-penetration tasks discussed in Sec.~\ref{sec:applications}; it is a task preview, while the paragraphs below focus on architectural ablations and what each design choice changes in field quality.

The representation ablations test part decomposition and pose conditioning: local rotations alone miss cross-joint corrective effects, while an uncompressed global pose adds irrelevant inputs. The rig-derived corrective code captures these effects compactly, and Scale FiLM has similar field accuracy to full affine FiLM with fewer parameters (\cref{tab:main_ablations}).

Metric-wavelength encoding preserves physical resolution, adaptive boxes follow the pose, and greater trunk depth improves field detail (\cref{tab:main_ablations}, \cref{fig:ablation_metamorphosis}c--g). A static pose-union box combines part extents across poses and can be loose for an individual configuration. Predicted boxes instead adapt to the part's current extent. Among blend variants, box-rim softmin is best on surface error, seam gap, and clean depenetration. No blend leads on every measure; full results are reported in \cref{tab:supp_blend_reduction}.

\subsection{Other skinned rigs}
\label{sec:exp_other_rigs}

\begin{figure}[t]
  \centering
  \includegraphics[width=\columnwidth]{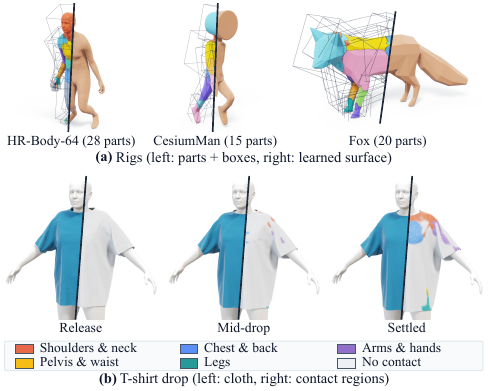}
  \caption{\textbf{\rigsdf applies to non-human glTF rigs and serves as a mesh-free cloth collider.} \textbf{(a)} The shared architecture reconstructs accurate zero-level-set surfaces on the human \texttt{HR-Body-64}, biped \texttt{CesiumMan}, and quadruped \texttt{Fox} rigs. \textbf{(b)} An unpinned $19.8\text{K}$-vertex T-shirt drops under damped gravity onto the learned \texttt{HR-Body-64} field across $46$ states, colored by contact region within $6\text{\,mm}$.}
  \label{fig:cloth_multirig}\label{fig:cloth_multi_rig}
\end{figure}

Beyond the human body, we train \rigsdf on the $15$-part biped \texttt{CesiumMan} and the $20$-part quadruped \texttt{Fox} from the Khronos glTF sample assets~\cite{khronos_gltf_samples}. Training on $10{,}000$ of the $12{,}500$ generated poses per rig yields sub-$0.45\text{\,mm}$ Chamfer distance and Near-MAE on the test splits (\cref{fig:cloth_multirig}a). These results illustrate how supervision from the rigged asset can support the same training pipeline across skeletal topologies, including artist-authored, auto-rigged, or AI-generated rigs without motion-capture datasets.

\subsection{Downstream tasks}
\label{sec:applications}
\label{sec:app_object_collision}
\label{sec:app_pose_fitting}
\label{sec:app_cloth_physics}

These downstream tasks use field queries in distinct settings: grasping optimizes object contact, self-penetration resolution reduces intersections across a whole pose, monocular self-contact fitting optimizes a pose to image evidence while resolving intersections, and cloth draping uses the field for body collision. The timing results above measure field queries, not the complete task solvers.

\noindent\textbf{Hand-Object Grasping.}
A compliant controller uses $d$ and $\nabla_{\mathbf{x}}d$ to guide the right hand to grasp the GRAB~\cite{taheri2020grab} \emph{Apple} and \emph{Hammer} under object-scale and shift perturbations; the full video is in the supplement (\cref{fig:hoi_contact,sec:supp_hoi_details}).

\noindent\textbf{Self-Penetration and Self-Contact.}
Self-penetration resolution queries source-part vertices against non-adjacent target fields and optimizes joint rotations using their gradients. Across $26$ colliding poses spanning interlocked fingers, limb collisions, and CMU frames, it reduces mean penetrating vertices from $382.9$ to $0.3$ and mean maximum depth to $0.04\text{\,mm}$, fully resolving $22$ of the $26$ poses, with at most $0.5\text{\,mm}$ residual depth on the rest. The official VolumetricSMPL self-collision loss~\cite{mihajlovic2025volumetricsmpl}, applied to our 28-part reimplementation, resolves $9$ of the $26$ poses and leaves $6.58\text{\,mm}$ mean depth (\cref{tab:selfpen_summary}). In a separate monocular fit~\cite{bogo2016smplify,muller2021tuch}, the self-contact penalty clears wrist-thigh penetrations at sub-pixel keypoint error (\cref{tab:hoi_depenetration_and_pose_fitting}, Panel B).

\noindent\textbf{Cloth Draping.}
\rigsdf serves as the sole body collider in the T-shirt draping task. Across the $46$ audited states, $91.4\%$ of part-vertex pairs fall outside the per-pose boxes, and the discrete mesh-based vertex audit found zero penetrating vertices (\cref{sec:supp_cloth}; \cref{fig:cloth_multirig}b shows the drape).

\section{Conclusion, limitations, and future work}
\label{sec:conclusion}
\label{sec:conclusion_summary}
\label{sec:conclusion_limitations}

\noindent\textbf{Conclusion.}
\rigsdf learns a real-time signed distance field for a skinned rig from the rig alone, with one shared architecture serving a 64-joint human body, a biped, and a quadruped. Compared with \volsmpl-28, it eliminates runtime posed meshes and point-cloud encoders, cutting per-pose setup time by $4.4\times$. Its off-surface distance and gradient accuracy, pose batching, and triangle-count-independent query cost are measured in the main comparisons. Downstream demonstrations include self-penetration resolution, grasping, monocular pose fitting with self-contact, and cloth draping.

\noindent\textbf{Limitations and future work.}
Our human experiments use the primary 64-joint body rig. \rigsdf has two method-level limits. First, it conditions on the current shape and pose, so it does not model history-dependent soft-tissue motion. Second, it represents the skinned body, while garments~\cite{grigorev2023hood,grigorev2024contourcraft}, hair, external objects, and internal anatomy~\cite{keller2024hit} need separate geometry.

\noindent\textbf{Future work.}
Directions include temporal deformation and continuous-time collision handling~\cite{kim2017data,li2020ipc}, plus richer scene and body geometry.

\clearpage
\section*{LLM Usage Statement}
We used Google Gemini, DeepSeek, and OpenAI GPT through OpenCode and non-public agent harnesses to support implementation, experimentation, and manuscript preparation, and the open-source Ming-3.0-tts-0.5B model to generate the narration for the supplementary presentation video. Coding agents developed and ran workflows for experiments, synthetic-data preparation, analysis, and figure production. During writing, these tools assisted with literature and citation checks, editing and restructuring the manuscript and supplement, and reviewer-style feedback on drafts. The authors take full responsibility for all submitted content.

{
    \small
    \bibliographystyle{ieeenat_fullname}
    \bibliography{main}
}

\clearpage
\begingroup
\setcounter{section}{0}
\setcounter{table}{0}
\setcounter{figure}{0}
\setcounter{equation}{0}
\renewcommand{\thesection}{S\arabic{section}}
\renewcommand{\thetable}{S\arabic{table}}
\renewcommand{\thefigure}{S\arabic{figure}}
\renewcommand{\theequation}{S\arabic{equation}}
\crefalias{section}{suppsection}
\crefalias{subsection}{suppsection}
\crefalias{subsubsection}{suppsection}
\crefalias{table}{supptable}
\crefalias{figure}{suppfigure}
\crefalias{equation}{suppequation}
\crefname{suppsection}{Sec.}{Secs.}\Crefname{suppsection}{Section}{Sections}
\crefname{supptable}{Tab.}{Tabs.}\Crefname{supptable}{Table}{Tables}
\crefname{suppfigure}{Fig.}{Figs.}\Crefname{suppfigure}{Figure}{Figures}
\crefname{suppequation}{Eq.}{Eqs.}\Crefname{suppequation}{Equation}{Equations}
\let\origsetcounter\setcounter
\renewcommand{\setcounter}[2]{\ifnum\pdfstrcmp{#1}{page}=0 \else\origsetcounter{#1}{#2}\fi}

\maketitlesupplementary
\setcounter{page}{1}
\renewcommand{\thesection}{S\arabic{section}}
\renewcommand{\thetable}{S\arabic{table}}
\renewcommand{\thefigure}{S\arabic{figure}}
\renewcommand{\theequation}{S\arabic{equation}}
\setcounter{topnumber}{4}
\setcounter{dbltopnumber}{4}
\renewcommand{\topfraction}{0.95}
\renewcommand{\dbltopfraction}{0.95}
\renewcommand{\floatpagefraction}{0.75}
\renewcommand{\dblfloatpagefraction}{0.75}
\renewcommand{\textfraction}{0.05}

\noindent This supplement presents method details (Sec.~\ref{sec:suppl_math}), extended CMU, GRAB, and OOD comparisons (Sec.~\ref{sec:suppl_volsmpl}), ablations (Sec.~\ref{sec:suppl_ablations}), H100 benchmarks (Sec.~\ref{sec:suppl_bvh}), and downstream tasks and other skinned rigs (Sec.~\ref{sec:suppl_apps}). Seven videos accompany it:
\begin{itemize}[leftmargin=*, itemsep=1pt, topsep=2pt]
\item \texttt{RigSDF\_\allowbreak supplementary\_\allowbreak video.mp4}: presentation video summarizing the method and results. The narration uses an AI-generated voice.
\item \texttt{video1\_\allowbreak grasping\_\allowbreak apple\_\allowbreak hammer.mp4}: right-hand grasping of the \emph{Apple} and \emph{Hammer}.
\item \texttt{video2\_\allowbreak interlocked\_\allowbreak fingers\_\allowbreak self\_\allowbreak penetration.mp4}: interlocked-hand self-penetration resolution.
\item \texttt{video3\_\allowbreak cloth\_\allowbreak draping.mp4}: an unpinned T-shirt settling on \texttt{HR-Body-64} with \rigsdf{} as collider.
\item \texttt{video4\_\allowbreak self\_\allowbreak penetration\_\allowbreak multi\_\allowbreak archetype.mp4}: self-penetration resolution across four pose types.
\item \texttt{video5\_\allowbreak temporal\_\allowbreak motion\_\allowbreak sequence.mp4}: continuous CMU motion reconstruction. Its overlay reports one-way temporal errors; the benchmark tables report two-way $256^3$ metrics.
\item \texttt{video6\_\allowbreak shape\_\allowbreak beta\_\allowbreak sweep.mp4}: a continuous sweep over the first two shape coefficients.
\end{itemize}

\section{Method details}
\label{sec:suppl_math}
\label{sec:suppl_compilation_posedirs_obbs}
\label{sec:suppl_reproducibility}

This section follows the main Method: it first specifies the rig representation, then the part conditioning and boxes, the blended field, and finally the training labels and evaluation rules.

\subsection{Per-rig architecture and hyperparameter settings}
Table~\ref{tab:per_rig_hyperparams} gives settings for the $64$-joint human rig (28 parts), the biped \texttt{CesiumMan} (15 parts), and the quadruped \texttt{Fox} (20 parts) from the Khronos glTF sample assets~\cite{khronos_gltf_samples}. The human rig uses SMPL-family components: a joint hierarchy, shape blendshapes, LBS weights, and pose correctives~\cite{loper2015smpl,pavlakos2019expressive}. Each primary bone defines a part; zero-weight helper joints merge into their parent (\cref{tab:supp_part_list}). The ten finger parts each use three articulated joints and a fixed fingertip joint. Part patches collect triangles with skinning weight $w_{v,p}>0.01$ and are dilated by two triangle rings across seams.

All rigs share the architecture and box/PE settings in Table~\ref{tab:per_rig_hyperparams}. Part-reduction temperatures are $3.0\text{ mm}$ for \texttt{HR-Body-64} and $1.5\text{ mm}$ for the other rigs; $\tau_{\text{OBB}}=0.999$ and $\tau_g=1.5\text{ mm}$ denote the box expectile and grasp attraction temperatures. Each secondary rig uses $12{,}500$ asset poses: $10{,}000$ for training and $1{,}250$ each for validation and testing. Test results are in Table~\ref{tab:multi_rig_generalization}; video6 shows an \texttt{HR-Body-64} shape sweep. \texttt{HR-Body-64} is our internal rig model; both secondary rigs use a 1-D scale instead of pose correctives ($k{=}0$).

\paragraph{Asset Attribution.} \href{https://github.com/KhronosGroup/glTF-Sample-Assets/blob/main/Models/CesiumMan/README.md}{CesiumMan} is \copyright{} 2017 Cesium, \href{https://creativecommons.org/licenses/by/4.0/}{CC BY 4.0}. The \href{https://github.com/KhronosGroup/glTF-Sample-Assets/blob/main/Models/Fox/README.md}{Fox} model is by PixelMannen (\href{https://creativecommons.org/publicdomain/zero/1.0/}{CC0}); its rigging and animation are \copyright{} 2014 tomkranis and its glTF conversion is \copyright{} 2017 AsoboStudio and scurest (both CC BY 4.0). We weld UV seams for both assets and subdivide the Fox mesh for offline supervision.

\begin{table*}[t]
\centering
\caption{\textbf{Per-rig architectural, training, and preprocessing settings.} All three rigs share the same $L{=}7$-layer part-MLP structure, comprising six Softplus hidden layers with $\beta_{\text{sp}}{=}100$, a linear output layer, rank-$48$ Scale FiLM, and $B_{\text{pe}}{=}8$ metric Fourier bands with $\lambda_0 = 1.0\text{ m}$, together with the expectile-ALS box predictor ($\tau_{\text{OBB}} = 0.999$). Mesh sizes are those of the posed rig mesh for \texttt{HR-Body-64} and of the processed mesh used offline to generate training labels for \texttt{CesiumMan} and \texttt{Fox}.}
\label{tab:per_rig_hyperparams}
\label{tab:supp_per_rig_hyperparams}
\label{tab:multi_rig_settings}
\vspace{-4pt}
\footnotesize
\setlength{\tabcolsep}{3.0pt}
\renewcommand{\arraystretch}{1.08}
\begin{tabular}{@{}lccccccp{3.8cm}@{}}
\toprule
\textbf{Rig Asset} & \textbf{Joints /} & \textbf{Verts $V$ /} & \textbf{Shape / Pose} & \textbf{Train} & \textbf{Box} & \textbf{Softmin} & \textbf{Offline Mesh} \\
 & \textbf{Parts} & \textbf{Faces $F$} & \textbf{Correctives} & \textbf{Poses} & $\mu_{\text{box}}$ / $q_{\text{box}}$ & $\tau$ & \textbf{Preprocessing} \\
\midrule
\textbf{\texttt{HR-Body-64}} (Human) & $64$ / $28$ & $37{,}105$ / $63{,}496$ & $100\;\boldsymbol{\beta}$, $k{=}96$ SVD & $4{,}000{,}000$ & $0.02\text{ m}$ / $4$ & $3.0\text{ mm}$ & Inside/outside sign on watertight sealed mesh \\
\textbf{\texttt{CesiumMan}} (Biped) & $19$ / $15$ & $2{,}338$ / $4{,}672$ & 1-D scale ($k{=}0$) & $10{,}000$ & $0.035\text{ m}$ / $4$ & $1.5\text{ mm}$ & UV-seam welding ($10^{-5}\text{ m}$) \\
\textbf{\texttt{Fox}} (Quadruped) & $24$ / $20$ & $1{,}154$ / $2{,}304$ & 1-D scale ($k{=}0$) & $10{,}000$ & $0.04\text{ m}$ / $4$ & $1.5\text{ mm}$ & UV-seam welding + planar midpoint subdiv. \\
\bottomrule
\end{tabular}
\vspace{-4pt}
\end{table*}

\begin{table}[!htbp]
\centering
\caption{\textbf{The $28$ parts of \texttt{HR-Body-64}} and the local joints that condition each part network (at most $S{=}4$). Paired parts exist once per body side. The fixed fingertip joint has no range of motion.}
\label{tab:supp_part_list}
\vspace{-4pt}
\footnotesize
\setlength{\tabcolsep}{3.0pt}
\renewcommand{\arraystretch}{1.05}
\begin{tabular}{@{}p{2.55cm}cp{3.85cm}@{}}
\toprule
\textbf{Part} & \textbf{Count} & \textbf{Driving joints} \\
\midrule
Pelvis & $1$ & pelvis, lower spine, left and right hip \\
Abdomen & $1$ & lower, middle, and upper spine \\
Chest & $1$ & upper spine, neck, left and right clavicle \\
Head and neck & $1$ & neck, head \\
Shoulder & $2$ & clavicle, shoulder \\
Upper arm & $2$ & shoulder, elbow \\
Forearm & $2$ & elbow, wrist \\
Palm & $2$ & wrist \\
Thumb, index, middle, ring, little finger & $10$ & three finger joints, fixed fingertip \\
Thigh & $2$ & hip, knee \\
Lower leg & $2$ & knee, ankle \\
Foot & $2$ & ankle, toe \\
\midrule
Total & $28$ & \\
\bottomrule
\end{tabular}
\vspace{-6pt}
\end{table}

\subsection{Patch-restricted SVD compression of pose correctives}
\label{sec:suppl_posedir_svd_details}
The goal is to summarize the rig's corrective responses in a fixed-size code for each part, so its local field can retain effects from joints beyond its immediate neighborhood.
In a linear blend skinning (LBS) rig with corrective pose blendshapes, the rest-pose template vertices $\mathbf{T}(\boldsymbol{\beta}, \boldsymbol{\theta}) \in \mathbb{R}^{3V}$ are displaced by shape blendshapes $\mathbf{S}\boldsymbol{\beta}$ and pose-dependent corrective offsets $\mathbf{P}^\top\mathbf{f}_{\text{pose}}(\boldsymbol{\theta})$. Here $\mathbf{f}_{\text{pose}}(\boldsymbol{\theta}) = \operatorname{vec}(\mathbf{R}_{2:J} - \mathbf{I}_3) \in \mathbb{R}^{M_{\text{rot}}}$ stacks the $(J{-}1)$ non-root joint rotation residuals, giving $M_{\text{rot}} = 9(J{-}1) = 567$ for $J{=}64$. Conditioning each part network on all $63$ global joint rotations in continuous 6D form~\cite{zhou2019continuity} (row~6 in Tab.~\ref{tab:v2_ablations_5m}) injects spurious correlations from distant limbs and increases the total trainable parameter count from $1.58\text{ M}$ to $1.93\text{ M}$. Conversely, conditioning only on the $S{=}4$ local bone rotations $\operatorname{rot6d}(\boldsymbol{\theta}_{\text{local},p}) \in \mathbb{R}^{24}$~\cite{zhou2019continuity} (row~5 in Tab.~\ref{tab:v2_ablations_5m}) leaves the part MLP blind to soft-tissue bulges driven by neighboring joints, raising Near-Surface MAE by $+45.8\%$ ($0.517 \to 0.754\text{ mm}$).

To capture all local corrective deformations compactly, let $\mathcal{V}_p$ denote the vertices of all surface triangles assigned to part $p$. Restricting the global pose-blendshape operator $\mathbf{P} \in \mathbb{R}^{M_{\text{rot}} \times 3V}$ to $\mathcal{V}_p$ forms the local operator $\mathbf{P}_p \in \mathbb{R}^{M_{\text{rot}} \times 3|\mathcal{V}_p|}$, whose transpose $\mathbf{P}_p^\top\mathbf{f}_{\text{pose}}(\boldsymbol{\theta}) \in \mathbb{R}^{3|\mathcal{V}_p|}$ produces the pose-corrective vertex displacements on part $p$. During one-time rig compilation, we compute the top $k{=}96$ unit left singular vectors $\mathbf{U}_{p,(:,1:k)} \in \mathbb{R}^{M_{\text{rot}} \times k}$ of $\mathbf{P}_p$ from the static rig operator alone. Each projected coefficient is standardized by its empirical standard deviation $s_{p,i} = \max\bigl(\operatorname{std}_{n \le 512}[\mathbf{u}_{p,i}^\top\mathbf{f}_{\text{pose}}(\boldsymbol{\theta}_n)],\, 10^{-6}\bigr)$ across $512$ poses drawn from the training sampler.
\begin{equation}
\begin{aligned}
\mathbf{P}_p &= \mathbf{U}_p \boldsymbol{\Sigma}_p \mathbf{V}_p^\top, \\[-2pt]
\mathbf{z}_{\text{SVD},p}(\boldsymbol{\theta}) &= \operatorname{diag}(\mathbf{s}_p)^{-1}\,\mathbf{U}_{p,(:,1:k)}^\top \mathbf{f}_{\text{pose}}(\boldsymbol{\theta}) \in \mathbb{R}^{k}.
\end{aligned}
\label{eq:suppl_svd_proj}
\end{equation}
The fixed-width projection in Eq.~\eqref{eq:suppl_svd_proj} produces a standardized $96$-D code for batched per-pose evaluation. Its setup requires one batched matrix-vector product ($<0.04\text{ ms}$ on GPU).

\begin{figure*}[t]
\centering
\includegraphics[width=\textwidth]{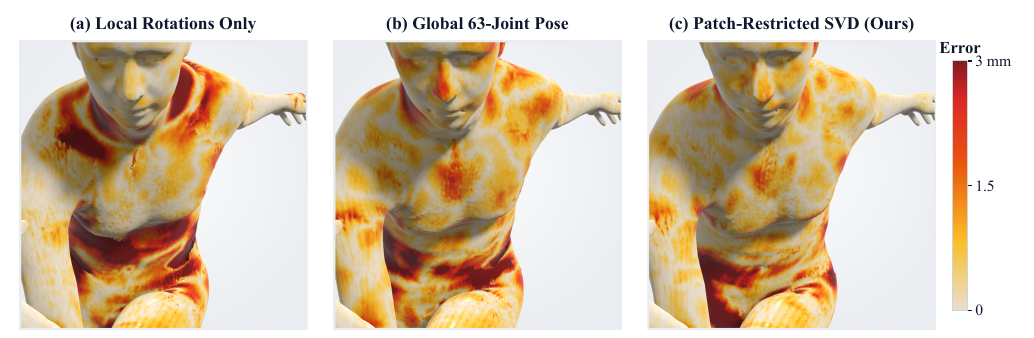}
\vspace{-6pt}
\caption{\textbf{Pose-corrective conditioning on the right shoulder.} Local rotations ($k{=}0$) miss bulges driven by neighboring joints; all $63$ global rotations add parameters and irrelevant inputs. Patch-restricted rank-$96$ SVD conditioning captures the deformations while preserving shoulder geometry.}
\label{fig:suppl_s2_posedir_svd}
\vspace{-4pt}
\end{figure*}

\subsection{Expectile-ALS dynamic bounding boxes}
\label{sec:suppl_expectile_als_derivation}
The box-fitting objective balances surface coverage against query cost: undersized boxes can exclude part of a posed surface, while oversized boxes include unnecessary query points. We therefore use an asymmetric fit that penalizes undersizing more heavily.
As in Sec.~\ref{sec:method_frames_boxes} of the main paper, part $p$'s box frame has translation $\mathbf{t}_p$ and rotation $\mathbf{R}_p = \mathbf{R}_{\text{FK},p}\mathbf{R}_{0,p}$, composing the bone's forward-kinematics rotation with its fixed rest-box orientation $\mathbf{R}_{0,p}$. The box is centered at a fixed offset $\mathbf{o}_p$ in box coordinates, given by the mean of the tight box midpoints over the calibration poses. While $\mathbf{R}_p$ tracks the rigid bone rotation, soft-tissue deformation, shape variation, and multi-joint skinning make the part's posed vertex patch $\mathcal{V}_p(\boldsymbol{\beta}, \boldsymbol{\theta})$ grow and shrink anisotropically in bone coordinates. A static worst-case pose-union box (row~9 in Tab.~\ref{tab:v2_ablations_5m}) is $9.5\times$ larger, lowers part culling from $92.4\%$ to $78.8\%$, and raises Chamfer distance from $0.508\text{ mm}$ to $0.857\text{ mm}$.

For calibration pose $i$, let $\mathbf{y}_{i,v} = \mathbf{R}_p^\top(\mathbf{v}_i - \mathbf{t}_p) - \mathbf{o}_p$ be the box-centered coordinates of vertex $v \in \mathcal{V}_p$, and let $\mathbf{h}_i = \max_{v \in \mathcal{V}_p} |\mathbf{y}_{i,v}|$ be the tight half-extents around $\mathbf{o}_p$. We predict log half-extents linearly from the part conditioning vector $\mathbf{c}_{p,i} \in \mathbb{R}^{220}$ of Eq.~\eqref{eq:conditioning_vector} in the main paper as $\log \hat{h}_{i,d} = \mathbf{w}_{p,d}^\top \mathbf{c}_{p,i} + b_{p,d}$ for each axis $d$. The weights are fitted offline by minimizing the asymmetric expectile loss at level $\tau_{\text{OBB}} = 0.999$:
\begin{equation}
\begin{aligned}
\mathcal{L}_{\tau_{\text{OBB}}}\bigl(\mathbf{W}_p, \mathbf{b}_p\bigr) &= \sum_{i=1}^{N_{\text{cal}}} \sum_{d=1}^{3} \omega_{\tau_{\text{OBB}}}\bigl(r_{i,d}\bigr)\, r_{i,d}^2 + \lambda_{\text{reg}}\bigl\|\mathbf{W}_p\bigr\|_F^2, \\[-2pt]
r_{i,d} &= \log h_{i,d} - \mathbf{w}_{p,d}^\top \mathbf{c}_{p,i} - b_{p,d},
\end{aligned}
\label{eq:suppl_expectile_als}
\end{equation}
where $\omega_\tau(r) = \tau$ if $r > 0$ (an undersized box that would clip the surface) and $\omega_\tau(r) = 1 - \tau$ otherwise, so undersizing costs $999\times$ more than oversizing. For fixed weights $\omega$, Eq.~\eqref{eq:suppl_expectile_als} is a ridge regression with an unpenalized intercept and $\lambda_{\text{reg}} = 10$, which we solve in closed form and reweight for $6$ iterations during offline rig compilation. At runtime, the half-extents are
\begin{equation}
\mathbf{h}_p(\mathbf{c}_p) = \operatorname{clip}\bigl(1.05\, \exp(\mathbf{W}_p^\top \mathbf{c}_p + \mathbf{b}_p),\; \mathbf{h}_{\min},\; \mathbf{h}_p^{\text{static}}\bigr),
\label{eq:suppl_box_halfextents}
\end{equation}
with a $5\%$ growth margin (equivalent to adding $\ln(1.05)$ to $\mathbf{b}_p$), a numerical lower floor $\mathbf{h}_{\min} = 0.1\text{ mm}$ per axis, and an upper clamp at the static pose-union box $\mathbf{h}_p^{\text{static}}$. Evaluating this linear layer costs one small matrix product per pose. Across the $1{,}000$ CMU test poses ($37.1\text{M}$ vertex-pose pairs and $63.5\text{M}$ triangle-pose pairs), the global union of these per-pose boxes covers $99.9987\%$ of surface vertices ($493$ uncovered vertex-pose pairs), $99.9978\%$ of surface triangles in at least one common part box, and $100.0\%$ of surface shell samples ($2{,}048$ per pose). At the same time, it skips $92.4\%$ of part-network evaluations on the evaluation probes described in Sec.~\ref{sec:suppl_bvh}.

\subsection{Box-penalized softmin blending, metric Fourier PE, and weight folding}
\label{sec:suppl_reduction_spectral_scaling}
\label{sec:suppl_boxrim_film_pe}
\paragraph{Box-Rim Attenuation and Softmin-Weighted Blending.}
Each part MLP predicts a local signed distance $\hat{d}_p(\mathbf{x})$ within its normalized box coordinate domain $\mathbf{x}_{\text{norm},p} \in [-1, 1]^3$. Near the boundary $\|\mathbf{x}_{\text{norm},p}\|_\infty \to 1$, a part network is outside its primary anatomical support and its distance extrapolations become unreliable. To prevent distant or grazed part boxes from corrupting the global reduction, we define a confidence score that combines the unsigned distance magnitude with a fourth-order box-rim penalty:
\begin{equation}
\begin{aligned}
\text{score}_p(\mathbf{x}) &= \bigl|\hat{d}_p(\mathbf{x})\bigr| + \mu_{\text{box}}\bigl\|\mathbf{x}_{\text{norm},p}\bigr\|_\infty^{q_{\text{box}}}, \\[-2pt]
w_p(\mathbf{x}) &= \frac{\exp(-\text{score}_p(\mathbf{x})/\tau)}{\sum_{j \in \mathcal{A}(\mathbf{x})} \exp(-\text{score}_j(\mathbf{x})/\tau)}, \\[-2pt]
d(\mathbf{x}) &= \sum_{p \in \mathcal{A}(\mathbf{x})} w_p(\mathbf{x})\,\hat{d}_p(\mathbf{x}),
\end{aligned}
\label{eq:suppl_softmin_blend}
\end{equation}
where $\mu_{\text{box}} = 0.02\text{ m}$, $q_{\text{box}} = 4$, and $\tau = 3.0\text{ mm}$. The outside-box branch is the nearest-box unsigned distance (Eq.~\eqref{eq:suppl_obb_fallback}); inside active boxes, the field is a weighted average of part predictions, not their minimum. Within a fixed active set, $d$ is a continuous convex combination of the active $\hat{d}_p$, with possible derivative kinks where $\hat{d}_p = 0$ (from the absolute-value term) or at coordinate ties in the $L_\infty$ norm. Differentiation gives $\nabla_{\mathbf{x}} d(\mathbf{x}) = \sum_{p \in \mathcal{A}(\mathbf{x})} w_p(\mathbf{x})\bigl[\nabla_{\mathbf{x}}\hat{d}_p(\mathbf{x}) + \frac{d(\mathbf{x}) - \hat{d}_p(\mathbf{x})}{\tau}\nabla_{\mathbf{x}}\text{score}_p(\mathbf{x})\bigr]$. The reported near-surface in-box P95 error is $1.44\text{ mm}$ (Tab.~\ref{tab:vs_volumetricsmpl_quant}).

Because each part network is trained on its own labels and blending is applied only at query time, the reduction variants are compared at inference on the same checkpoint across the $1{,}000$ CMU test poses (Tab.~\ref{tab:supp_blend_reduction}). Softmin with the box-wall penalty leads on surface error, seam gap, and clean depenetration; removing the penalty worsens these outcomes. Hard Argmin has lower Near-MAE, gradient-angle, and Eikonal errors, but worse surface and seam metrics and clean depenetration. Hard Min performs poorly on interior distances and overshoots during depenetration. The table reports all outcomes, including fixed-step results and oscillations.

\begin{table*}[t]
\centering
\caption{\textbf{Inference-time part-reduction and box-wall penalty ablation} on the same checkpoint and $1{,}000$ CMU test poses ($256^3$ reconstruction). Every variant uses the nearest-box distance outside active boxes. Clean depenetration ends between $1\text{ mm}$ inside and $5\text{ mm}$ outside; parenthesized values use fixed $1\text{ mm}$ steps. Hard Min resolves $95.4\%$, resolves cleanly $90.8\%$, and oscillates on $17.7\%$. \textbf{Bold}: best; \underline{underlined}: second best.}
\label{tab:supp_blend_reduction}
\label{tab:supp_reduction_ablation}
\vspace{-4pt}
\footnotesize
\setlength{\tabcolsep}{5.5pt}
\renewcommand{\arraystretch}{1.08}
\resizebox{\textwidth}{!}{%
\begin{tabular}{@{}lccccccc@{}}
\toprule
\textbf{Inference Reduction Rule ($\mathbf{x}$ Inside Active Boxes $\mathcal{A}(\mathbf{x})$)} & \textbf{CD (mm) $\downarrow$} & \textbf{HD95 (mm) $\downarrow$} & \textbf{Seam Gap (mm) $\downarrow$} & \textbf{Near-MAE (mm) $\downarrow$} & \textbf{Grad.\ Angle ($^\circ$) $\downarrow$} & \textbf{Eikonal $\downarrow$} & \textbf{Clean Depen.\ (\%) $\uparrow$} \\
\midrule
\rowcolor{gray!12}
\textbf{Softmin + Box-Wall Penalty ($\tau{=}3\text{ mm}, \mu_{\text{box}}{=}0.02\text{ m}$, Ours)} & $\mathbf{0.508}$ & $\mathbf{1.742}$ & $\mathbf{0.784}$ & $\underline{0.517}$ & $\underline{6.35}$ & $\underline{0.116}$ & $\mathbf{95.0}$ ($\mathbf{96.3}$) \\
Unpenalized Softmin ($\tau{=}3\text{ mm}, \mu_{\text{box}}{=}0$) & $0.602$ & $2.174$ & $1.387$ & $0.591$ & $10.16$ & $0.231$ & $\underline{94.2}$ ($92.5$) \\
Hard Argmin + Box-Wall Penalty ($\tau{=}0, \mu_{\text{box}}{=}0.02\text{ m}$) & $\underline{0.531}$ & $\underline{1.908}$ & $\underline{0.953}$ & $\mathbf{0.491}$ & $\mathbf{5.12}$ & $\mathbf{0.073}$ & $92.8$ ($\underline{94.7}$) \\
Hard Min (CSG Union $\min_{p} \hat{d}_p$) & $1.273$ & $4.682$ & $2.723$ & $10.528$ & $17.31$ & $2.121$ & $90.8$ ($69.6$) \\
\bottomrule
\end{tabular}%
}
\vspace{-4pt}
\end{table*}

\paragraph{Points Outside All Boxes.}
When no box contains $\mathbf{x}$, that is, $\mathcal{A}(\mathbf{x}) = \emptyset$, the runtime kernel returns the unsigned distance to the nearest part box,
\begin{equation}
d(\mathbf{x}) = \min_{p} \bigl\|\max\bigl(|\mathbf{x}_{\text{local},p}| - \mathbf{h}_p(\mathbf{c}_p),\, \mathbf{0}\bigr)\bigr\|_2,
\label{eq:suppl_obb_fallback}
\end{equation}
with the absolute value and maximum taken per axis and $\mathbf{x}_{\text{local},p} = \mathbf{R}_p^\top(\mathbf{x} - \mathbf{t}_p) - \mathbf{o}_p$ as in Sec.~\ref{sec:suppl_expectile_als_derivation}. The fallback evaluates in closed form without a part MLP and has unit gradient almost everywhere outside the boxes. It lower-bounds true clearance only when the box union contains the body volume; sampled coverage is reported in Sec.~\ref{sec:suppl_expectile_als_derivation}. Solvers, metrics, and field slices use this branch whenever no box is active.

\paragraph{Metric-Wavelength Fourier Positional Encoding.}
Normalized Fourier frequencies vary in physical scale with box size~\cite{mildenhall2020nerf,tancik2020fourier}. We instead apply $B_{\text{pe}}{=}8$ dyadic bands to box-aligned metric coordinates $\mathbf{x}_{\text{local},p} = \mathbf{R}_p^\top(\mathbf{x} - \mathbf{t}_p) - \mathbf{o}_p = \mathbf{h}_p(\mathbf{c}_p) \odot \mathbf{x}_{\text{norm},p}$, using base wavelength $\lambda_0 = 1.0\text{ m}$.
\begin{equation}
\begin{aligned}
\boldsymbol{\phi}_p(\mathbf{x}) = \bigl[\mathbf{x}_{\text{norm},p},\, &\sin(2\pi 2^b \mathbf{x}_{\text{local},p}/\lambda_0), \\[-2pt]
&\cos(2\pi 2^b \mathbf{x}_{\text{local},p}/\lambda_0)\bigr]_{b=0}^{B_{\text{pe}}-1}.
\end{aligned}
\label{eq:suppl_metric_pe}
\end{equation}
At $B_{\text{pe}}{=}8$, the finest physical wavelength is $\lambda_0 / 2^7 = 7.81\text{ mm}$ across parts, independent of box size.

\begin{figure*}[t]
\centering
\includegraphics[width=\textwidth]{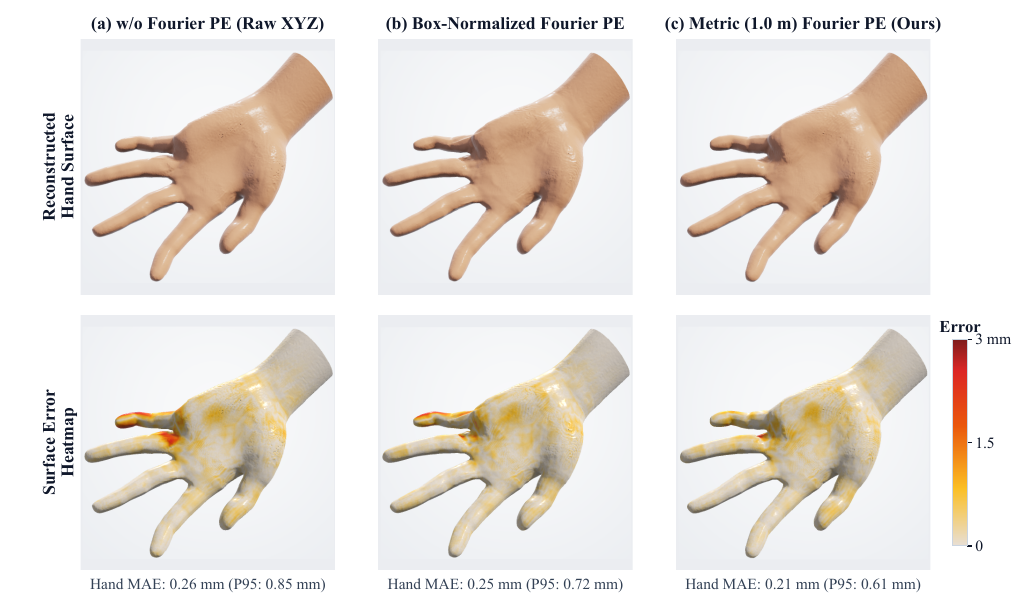}
\vspace{-6pt}
\caption{\textbf{Positional encoding on articulated fingers.} Without Fourier encoding, finger creases and contours are oversmoothed. Normalized-coordinate frequencies distort physical wavelengths across differently sized parts. Fixed metric wavelengths preserve these details; quantitative ablations are in Tab.~\ref{tab:v2_ablations_5m}.}
\label{fig:suppl_s5_metric_pe_film}
\vspace{-4pt}
\end{figure*}
\paragraph{Exact Algebraic Folding of Scale FiLM Weights.}
In each part MLP, the conditioning vector $\mathbf{c}_p \in \mathbb{R}^{220}$ maps through the bias-free rank-$48$ projection $\boldsymbol{\gamma}_p(\mathbf{c}_p) = \mathbf{B}_p(\mathbf{H}_p\mathbf{c}_p)$ ($\mathbf{H}_p \in \mathbb{R}^{48 \times D_{\text{cond}}}$, $\mathbf{B}_p \in \mathbb{R}^{6W \times 48}$, $28{,}992$ parameters per part for $D_{\text{cond}}{=}220, W{=}64$) to six hidden-layer modulation vectors $\boldsymbol{\gamma}_{p,\ell}(\mathbf{c}_p) \in \mathbb{R}^W$. Scale FiLM~\cite{perez2018film} modulates each pre-activation $\mathbf{z}_{p,\ell}$.
\begin{equation}
\begin{aligned}
\mathbf{z}_{p,\ell}(\mathbf{x}) &= \mathbf{W}_{p,\ell}\mathbf{h}_{p,\ell-1}(\mathbf{x}) + \mathbf{b}_{p,\ell}, \\
\mathbf{h}_{p,\ell}(\mathbf{x}) &= \sigma\bigl(\mathbf{z}_{p,\ell}(\mathbf{x}) \odot \bigl(\mathbf{1} + \boldsymbol{\gamma}_{p,\ell}(\mathbf{c}_p)\bigr)\bigr).
\end{aligned}
\label{eq:suppl_scale_film}
\end{equation}
Full affine FiLM also predicts an additive shift, $\mathbf{z}_{p,\ell} \odot (\mathbf{1} + \boldsymbol{\gamma}_{p,\ell}) + \boldsymbol{\delta}_{p,\ell}$. The encoding $\boldsymbol{\phi}_p(\mathbf{x}) \in \mathbb{R}^{51}$ of Eq.~\eqref{eq:suppl_metric_pe} enters the first layer, and the skip connection appends it again to the output of the third hidden layer, so that the fourth layer receives $[\mathbf{h}_{p,3}(\mathbf{x}) \,\|\, \boldsymbol{\phi}_p(\mathbf{x})] \in \mathbb{R}^{115}$. With six Softplus ($\beta_{\text{sp}}{=}100$) hidden layers of width $64$ and a linear output layer ($L = 7$ layers in total), this gives $27{,}457$ trunk parameters per part.

Because $\boldsymbol{\gamma}_{p,\ell}(\mathbf{c}_p)$ depends only on the shape and pose $(\boldsymbol{\beta}, \boldsymbol{\theta})$ and is constant with respect to $\mathbf{x}$, we fold the modulation into effective per-pose weights and biases once per pose during setup ($0.901\text{ ms}$ for all $28$ parts on H100).
\begin{equation}
\begin{aligned}
\widetilde{\mathbf{W}}_{p,\ell}(\mathbf{c}_p) &= \operatorname{diag}\bigl(\mathbf{1} + \boldsymbol{\gamma}_{p,\ell}(\mathbf{c}_p)\bigr)\mathbf{W}_{p,\ell}, \\
\widetilde{\mathbf{b}}_{p,\ell}(\mathbf{c}_p) &= \bigl(\mathbf{1} + \boldsymbol{\gamma}_{p,\ell}(\mathbf{c}_p)\bigr) \odot \mathbf{b}_{p,\ell}.
\end{aligned}
\label{eq:suppl_weight_folding}
\end{equation}
During spatial query evaluation, the part network executes as a plain unconditioned MLP $\mathbf{h}_{p,\ell}(\mathbf{x}) = \sigma(\widetilde{\mathbf{W}}_{p,\ell}\mathbf{h}_{p,\ell-1}(\mathbf{x}) + \widetilde{\mathbf{b}}_{p,\ell})$ with zero runtime conditioning overhead.


\begin{table*}[t]
\centering
\caption{\textbf{Part decomposition and capacity amortization ($P=28$ parts vs.\ $P=1$ monolithic baseline)} on the $1{,}000$-pose \texttt{HR-Body-64} test set ($5$ million steps, identical per-step supervision budget). Decomposing the body into $P=28$ bone-local parts reduces Near-MAE by $15.4\times$ over an equal-width monolithic trunk ($W=64$) and by $10.4\times$ over a trunk-parameter-matched monolithic MLP ($W=381$), while per-pose part boxes skip $92.4\%$ of part-network evaluations ($2.13 / 28$ active parts per query; $205.3\text{ Mpts/s}$ median on $1\text{M}$ uniform queries over $10$ poses on H100). Each pose caches $0.77\text{M}$ folded trunk weights plus ${\sim}11\text{ KB}$ of OBB state ($1.66\text{ MiB}$ in \texttt{bfloat16} / $2.94\text{ MiB}$ in \texttt{fp32}), while the shared one-time model and setup parameters ($1.58\text{M}$ learned trunk + FiLM weights and $1.54\text{M}$ frozen precomputed rig, SVD, and OBB constants = $3.13\text{M}$ floats, or $6.00\text{ MiB}$ in \texttt{bfloat16} / $11.92\text{ MiB}$ in \texttt{fp32}) are loaded once and shared across all poses. In the active-part row, In-Box averages only over evaluation probes inside at least one part box, and All Probes averages over every evaluation probe.}
\label{tab:suppl_s6_capacity_amortization}
\label{tab:suppl_s6_capacity}
\vspace{-4pt}
\footnotesize
\setlength{\tabcolsep}{5pt}
\renewcommand{\arraystretch}{1.10}
\resizebox{\textwidth}{!}{%
\begin{tabular}{@{}lrrr@{}}
\toprule
\textbf{Architectural / Empirical Property} &
\textbf{\rigsdf ($P{=}28$, Ours)} &
\textbf{Monolithic Iso-Width ($W{=}64$)} &
\textbf{Monolithic Iso-Trunk ($W{=}381$)} \\
\midrule
\multicolumn{4}{@{}l}{\textit{\textbf{A. Structural \& Compute Parameterization}}} \\
Number of Articulated Sub-Networks ($P$) & $\mathbf{28}$ (anatomical parts) & $1$ (global body) & $1$ (global body) \\
Coordinate Frame & Per-bone $\mathrm{SE}(3)$ + dynamic OBB & Global root-aligned OBB & Global root-aligned OBB \\
Trunk Width $\times$ Depth ($W \times L$) & $64 \times 7$ (per part) & $64 \times 7$ (global) & $381 \times 7$ (global) \\
Pose \& Shape Conditioning ($D_{\text{cond}}$) & $220\text{-D}$ per part (Scale FiLM) & $574\text{-D}$ global ($100 + 63{\times}6 + 96$ SVD) & $574\text{-D}$ global ($100 + 63{\times}6 + 96$ SVD) \\
Trunk Parameters (Folded Inference) & $768{,}796$ ($27.5\text{K} / \text{part}$) & $\mathbf{27{,}457}$ & $767{,}335$ ($1.00\times$ \rigsdf{} trunk) \\
Total Trainable Parameters (with FiLM) & $1{,}580{,}572$ ($56.4\text{K} / \text{part}$) & $\mathbf{73{,}441}$ & $904{,}615$ \\
Active Parts Evaluated per Query (In-Box / All Probes) & $\mathbf{2.37} \;/\; \mathbf{2.13}$ of $28$ ($92.4\%$ culled) & $1.00$ of $1$ ($0.2\%$ culled) & $1.00$ of $1$ ($0.2\%$ culled) \\
Amortized Active Trunk Params / Query & $58.5\text{K}$ (after $92.4\%$ OBB culling) & $\mathbf{27.5\text{K}}$ & $767.3\text{K}$ ($13.1\times$ active compute) \\
\midrule
\multicolumn{4}{@{}l}{\textit{\textbf{B. Geometric Accuracy \& Contact Readiness ($1{,}000$ Test Poses)}}} \\
$256^3$ Marching-Cubes Chamfer (mm) $\downarrow$ & $\mathbf{0.508}$ & $7.252$ ($14.3\times$ worse) & $5.065$ ($10.0\times$ worse) \\
$256^3$ Hausdorff 95th Percentile $\text{HD}_{95}$ (mm) $\downarrow$ & $\mathbf{1.742}$ & $34.118$ ($19.6\times$ worse) & $20.271$ ($11.6\times$ worse) \\
$256^3$ Surface F-Score \texttt{F1@1mm} (\%) $\uparrow$ & $\mathbf{90.7\%}$ & $19.3\%$ & $22.4\%$ \\
$256^3$ Surface Normal Angle Error ($^\circ$) $\downarrow$ & $\mathbf{7.20^\circ}$ & $18.94^\circ$ & $12.98^\circ$ \\
Near-Surface MAE ($|d_{\text{GT}}| < 50\text{ mm}$, mm) $\downarrow$ & $\mathbf{0.517}$ & $7.973$ ($15.4\times$ worse) & $5.367$ ($10.4\times$ worse) \\
Band MAE (Near-Surface + Seam Strata, mm) $\downarrow$ & $\mathbf{0.382}$ & $6.806$ ($17.8\times$ worse) & $4.368$ ($11.4\times$ worse) \\
World-Space Collision Detection F1 $\uparrow$ & $\mathbf{0.9433}$ & $0.7536$ & $0.7745$ \\
In-Box Eikonal Error $\||\nabla d| - 1\|$ $\downarrow$ & $\mathbf{0.116}$ & $0.497$ & $0.435$ \\
In-Box Gradient Angle Error ($^\circ$) $\downarrow$ & $\mathbf{6.35^\circ}$ & $20.76^\circ$ & $16.37^\circ$ \\
Iterative Depenetration Resolution Rate (\%) $\uparrow$ & $\mathbf{95.0\%}$ & $52.9\%$ & $56.2\%$ \\
Mean Final Residual Penetration Depth (mm) $\downarrow$ & $\mathbf{0.248}$ & $2.642$ ($10.7\times$ worse) & $2.168$ ($8.7\times$ worse) \\
\bottomrule
\end{tabular}%
}
\vspace{-6pt}
\end{table*}

\subsection{Training objective, sampling, and evaluation rules}
\label{sec:suppl_training_objective}
\paragraph{Loss and Optimization.}
Each part network is trained on its own labels only, so the blended field never enters the loss. With $\operatorname{clip}_a$ clamping to $[-a, a]$, the loss over a batch of poses, parts $p$, and training points $\mathbf{x}$ with labels $d_p(\mathbf{x})$ is
\begin{equation}
\begin{aligned}
\mathcal{L} &= \operatorname*{mean}_{b,p,\mathbf{x}} \Bigl[\tilde{w}(d_p)\,\bigl|\operatorname{clip}_{\delta}(\hat{d}_p) - \operatorname{clip}_{\delta}(d_p)\bigr| \\[-2pt]
&\qquad\qquad + \lambda_{\text{far}}\bigl|\hat{d}_p - \operatorname{clip}_{T}(d_p)\bigr|\Bigr] \\[-2pt]
&\quad + \lambda_{\text{eik}} \operatorname*{mean}_{b,\mathbf{x}:\,|d_q| \le T} \bigl(\|\nabla_{\mathbf{x}}\hat{d}_q\|_2 - 1\bigr)^2,
\end{aligned}
\label{eq:suppl_training_loss}
\end{equation}
with $\delta = 0.1\text{ m}$, $T = 0.15\text{ m}$, and $\lambda_{\text{far}} = 0.02$. The surface weight $w(d) = 1 + 9\exp(-|d|/2\text{ mm})$ is normalized to mean one over the batch, giving $\tilde{w}$. The per-part signed-distance labels pair each part's Euclidean distance magnitude with the training-time inside/outside labeling. The Eikonal term~\cite{gropp2020implicit} regularizes spatial gradient norm. The regularizer is evaluated on a single part $q = (\text{step} \bmod P)$ per step in metric part-local coordinates with weight $\lambda_{\text{eik}} = 3.85 \times 10^{-6}$ ramped in linearly over the first $10\text{K}$ steps.

We use AdamW with weight decay $10^{-2}$ and gradient clipping at a global norm of $0.5$. The learning rate warms up linearly to $10^{-3}$ over $10\text{K}$ steps and then follows a cosine decay to $10^{-5}$ over $5$ million steps. In the default configuration, each step uses $B_{\text{poses}} = 16{,}384$ poses and a fixed subset of $K_{\text{pts}} = 32$ points per part and pose ($B_{\text{poses}}{\times}K_{\text{pts}} = 524{,}288$ points/part/step) across $5$ million training steps in \texttt{bfloat16} arithmetic. The rank-$96$ patch bases come from the rig's pose-corrective operator alone, with per-coefficient standard deviations estimated over $512$ poses drawn from the training sampler. The expectile box predictor, box centers $\mathbf{o}_p$, and static clamps $\mathbf{h}_p^{\text{static}}$ are fit on $N_{\text{cal}} = 3{,}992{,}000$ accepted training poses, with one $8{,}000$-pose shard held out. Finally, rest-box orientations $\mathbf{R}_{0,p}$ align each bone's rest vector with local $+X$ via Gram--Schmidt against world $+Y$ (or $+X$ if $|x_y| \ge 0.9$), and joint limits use intrinsic \texttt{XYZ} Euler bounds.

\paragraph{Training Points.}
Precomputed training shards store a candidate pool of up to $256$ points per part and pose across four equal strata. These comprise $25\%$ tight near-surface points with Gaussian jitter $\sigma = 0.010\,\max_d h_{p,d}$, $25\%$ loose near-surface points with $\sigma = 0.032\,\max_d h_{p,d}$, $25\%$ points near the surface patches of kinematic neighbors, and $25\%$ uniform points inside the part's per-pose box. The default optimizer uses a fixed subset of $K_{\text{pts}} = 32$ points per part ($8$ tight near-surface, $8$ loose near-surface, $8$ neighbor-patch, and $8$ uniform box-interior, giving $16$ near-surface, $8$ neighbor, and $8$ box-interior points). The iso-compute batch-factorization ablations ($K_{\text{pts}} \in \{64, 128, 256\}$ in Tab.~\ref{tab:v2_ablations_5m}, rows~10--12) use $64$, $128$, or $256$ points per part from the same precomputed shard pool. Each label is a per-part signed distance to its surface patch, using the training-time inside/outside labeling.

\paragraph{Per-Joint Angle Intervals and Synthetic Poses.}
The interval bounds define permitted ranges, not training pose sequences. Training requires only two scalar bounds $[\boldsymbol{\theta}_{\min}, \boldsymbol{\theta}_{\max}]$ per Euler axis for each joint ($2 \times 3$ numbers per joint, with no 3D scans, pose sequences, or inter-joint correlations). Any source works, such as anatomical limits, artist ranges, or motion statistics; for convenience, \texttt{HR-Body-64} uses per-axis $[\text{P0.5}, \text{P99.5}]$ percentiles of motion-capture joint angles, with fingertip and eye joints held fixed. The percentiles were computed with all evaluation poses excluded, so they are disjoint from every test pose; only the resulting bounds enter training. Synthetic training poses are generated by independently sampling joints inside them. Because 1D marginal bounds form an axis-aligned hyper-box on each axis independently, we test generalization beyond these intervals on three complementary suites. These suites are the $269$ out-of-hull CMU test poses that exceed at least one training bound (Tab.~\ref{tab:ood_random_test100}A), the $100$ unseen GRAB full-body and bimanual articulated-hand manipulation poses (Tab.~\ref{tab:grab_test100}), and the $100$ synthetic random OOD stress-test poses in Tab.~\ref{tab:ood_random_test100}B, which include unconstrained $\mathrm{SO}(3)$ random rotations and $100$--$135\%$ beyond-ROM extrapolation.

During synthetic data generation, joint angles are drawn independently per joint and Euler axis inside these intervals, with the pitch drawn uniformly in its sine. A cap on the $L_2$ norm of the normalized angles at $1.15$ times their $L_\infty$ norm shrinks the corners of each joint's interval box. Half of the poses are core poses, in which each joint keeps, with probability $0.8$, a draw from its interval scaled by $0.6$ toward zero, while all other joints and poses use the full intervals at zero global orientation. Shapes come from an independent two-tier mixture: in the core tier all $100$ coefficients follow $\mathcal{N}(0, 1.5^2)$ truncated at $3.5$, and in the outer tier the first $16$ are instead uniform in $[-5.5, 5.5]$. A pose is discarded as self-intersecting when at least three posed vertices have a generalized winding number above $1.5$~\cite{jacobson2013robust} and belong to a pair of parts that may not touch, keeping about $45\%$ of sampled poses.

\paragraph{Depenetration Rule.}
For the depenetration metric, each test pose provides $512$ interior starting points between $2$ and $25\text{ mm}$ below the surface, half of them near part seams. Each point moves along the normalized field gradient by the predicted depth, capped at $5\text{ mm}$ per step,
\begin{equation}
\mathbf{x}_{t+1} = \mathbf{x}_t + \min\bigl(\max(0, -d(\mathbf{x}_t)),\, 5\text{ mm}\bigr)\, \frac{\nabla d(\mathbf{x}_t)}{\|\nabla d(\mathbf{x}_t)\|_2},
\label{eq:suppl_depenetration}
\end{equation}
for at most $50$ steps and stops once $d(\mathbf{x}_t) \ge 0$. A point is resolved if its final ground-truth distance is at least $-1\text{ mm}$ and stuck if it is below $-2\text{ mm}$, and a trajectory oscillates if two consecutive steps point in opposite directions.

\subsection{Metric definitions}
\label{sec:suppl_metric_definitions}
Evaluation protocols are population-specific. Surface CD is symmetric and bidirectional on $256^3$ reconstructions. Near-MAE is measured on each model's stratified in-box pool with $|d_{\text{GT}}|<50\text{ mm}$, and Band-MAE reports distance error for strata 1--3. Eikonal error is mean absolute deviation of the predicted gradient norm from one; gradient angle compares normalized predicted and reference gradients using the clipped cosine. Surface F1 combines precision and recall at a $1\text{ mm}$ distance threshold, and seam gap measures unsigned-distance mismatch between adjacent parts at ground-truth seams.

For world-space probes, View B uses each model's own active-box population; View A evaluates the same probes over the full world-space population, using the nearest-box branch outside \rigsdf{} boxes. The $3.8\times$ near-surface distance and $6.3\times$ mean gradient-angle reductions in the main text use View~B. The $50\text{ mm}$ restriction is specified for the distance measure; the View~B gradient-angle mean is reported separately. \Cref{tab:main_sota_comparison} reports Near-MAE on the stratified pool; \cref{tab:vs_volumetricsmpl_quant} reports both near-surface and full-population View~B MAE. View~A gives $2.916$ versus $0.887\text{ mm}$ near-surface MAE and $38.15^\circ$ versus $8.50^\circ$ mean gradient angle, $3.29\times$/$4.49\times$ lower. Both use the $16{,}384$-probe mix ($65\%$ surface-jittered, $25\%$ seam-jittered, $10\%$ uniform) described below. Depenetration uses the starts, step cap, and stopping rule above. A resolved point ends at ground-truth distance at least $-1\text{ mm}$; clean resolution ends from $-1$ to $+5\text{ mm}$, as in the same-checkpoint reduction table.

\section{Extended comparison with VolumetricSMPL and OOD generalization}
\label{sec:suppl_volsmpl}
\label{sec:suppl_volsmpl_detailed}
\label{sec:suppl_competitor_systems_apps}
\label{sec:suppl_robustness}
\label{sec:suppl_hands_flexion_shape}
\label{sec:suppl_stats}

\subsection{Full 1,000-pose geometric, field, and contact evaluation}
Tables~\ref{tab:sota_geometry}, \ref{tab:sota_collision_speed}, \ref{tab:vs_volumetricsmpl}, and \ref{tab:vs_volumetricsmpl_quant} report the full $1{,}000$-pose comparison~\cite{mihajlovic2025volumetricsmpl}. The results use three distinct populations: surface reconstructions, each model's own stratified in-box pool, and shared world-space probes reported under Views A and B. These are distinct evaluation/query populations within the comparison, not disjoint test suites: the 1,000-pose comparison is on CMU~\cite{cmu_mocap}, and the following subsections describe the CMU, GRAB, and synthetic OOD test pose suites. Both models use the same $4\text{M}$-pose dataset and $5$ million steps; articulated finger poses from a separate capture source are evaluation-only. We implement the released \volsmpl{} architecture on all 28 anatomical parts of \texttt{HR-Body-64}. The architecture comprises a PointNet~\cite{qi2017pointnet} mesh encoder, neural blend-weight MLPs, and dual-head occupancy and unsigned-distance decoders.

\paragraph{Training Recipes.}
The \volsmpl{}-28 reimplementation uses the reference loss and point-sampling scheme~\cite{mihajlovic2025volumetricsmpl}, with Adam and a cosine learning rate from $5\times10^{-4}$ to $10^{-5}$ without warmup; the training recipes differ in optimizer and per-step query allocation. Before retraining on our rig we validated the reimplementation in the $15$-part SMPL-X PosePrior protocol~\cite{pavlakos2019expressive}, where it is consistent with the accuracy reported in the original paper~\cite{mihajlovic2025volumetricsmpl}. The \rigsdf{} recipe is specified in Sec.~\ref{sec:suppl_training_objective}.

\begin{figure*}[t]
\centering
\includegraphics[width=\textwidth]{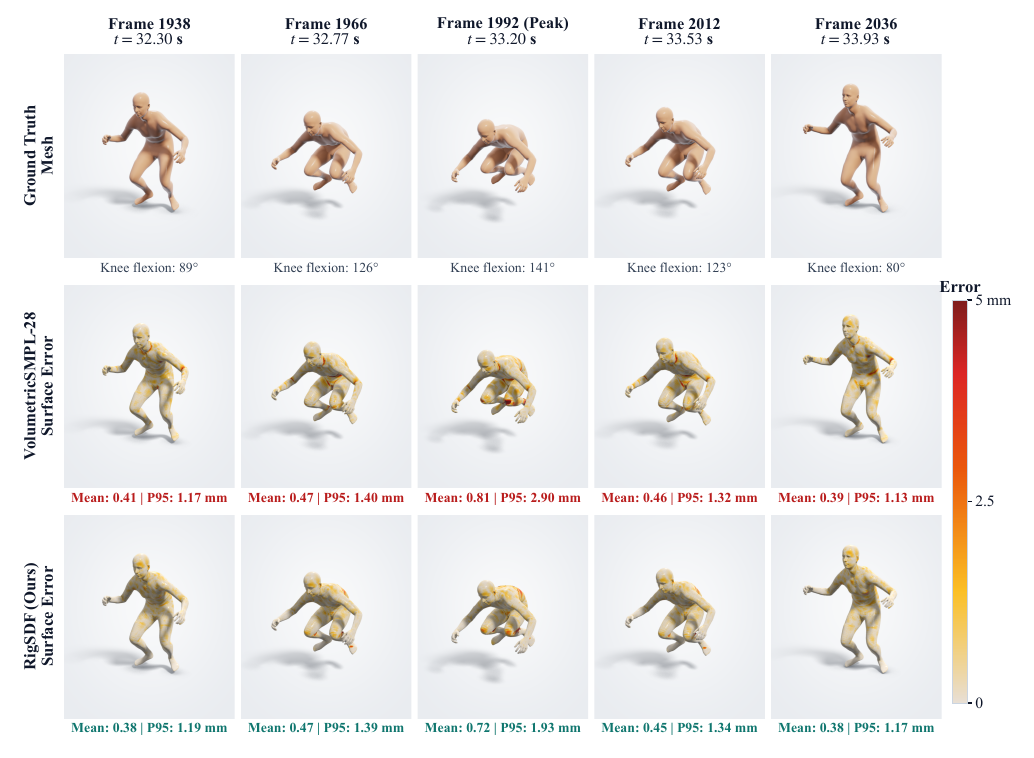}
\vspace{-6pt}
\caption{\textbf{Qualitative high-flexion squat sequence.} Five frames from a continuous CMU squat, including peak knee flexion, show cross-part seam and groin-fold artifacts in \volsmpl{}-28.}
\label{fig:suppl_s8_high_flexion}
\vspace{-4pt}
\end{figure*}


\begin{table*}[t]
\centering
\caption{\textbf{Geometric reconstruction, near-surface accuracy, and contact readiness across pose regimes} on the $1{,}000$-pose \texttt{HR-Body-64} test set ($5$ million steps for all models). Both \rigsdf and \volsmpl-28 achieve mean surface Chamfer distance below $0.55\text{ mm}$ over the $1{,}000$ test poses, while \rigsdf achieves $3.8\times$ lower near-surface MAE ($0.517$ vs.\ $1.952\text{ mm}$), $4.5\times$ lower Band MAE ($0.382$ vs.\ $1.713\text{ mm}$), $5.7\times$ smaller cross-part seam gap ($0.784$ vs.\ $4.441\text{ mm}$), $6.3\times$ lower gradient angle error ($6.35^\circ$ vs.\ $40.07^\circ$), and $+21.3\text{ pp}$ higher depenetration resolution ($95.0\%$ vs.\ $73.7\%$).}
\label{tab:sota_geometry}
\vspace{-4pt}
\footnotesize
\setlength{\tabcolsep}{4.0pt}
\renewcommand{\arraystretch}{1.08}
\resizebox{\textwidth}{!}{%
\begin{tabular}{@{}llrrrrrrrrrrr@{}}
\toprule
\textbf{Method} & \textbf{Regime ($N$ Poses)} &
\textbf{CD $256^3$} & \textbf{$\text{HD}_{95}$ $256^3$} & \textbf{\texttt{F1@1mm}} &
\textbf{Norm.\ $256^3$} & \textbf{Seam Gap} & \textbf{Near MAE} & \textbf{Band MAE} &
\textbf{Sign Acc.} & \textbf{Eikonal} & \textbf{Grad.\ $\angle$} & \textbf{Depen.} \\
 & & \textbf{(mm) $\downarrow$} & \textbf{(mm) $\downarrow$} & \textbf{(\%) $\uparrow$} &
\textbf{($^\circ$) $\downarrow$} & \textbf{(mm) $\downarrow$} & \textbf{(mm) $\downarrow$} & \textbf{(mm) $\downarrow$} &
\textbf{(\%) $\uparrow$} & \textbf{MAE $\downarrow$} & \textbf{($^\circ$) $\downarrow$} & \textbf{(\%) $\uparrow$} \\
\midrule
\rowcolor{gray!12}
\textbf{\rigsdf (Ours)} & \textbf{All Poses ($1{,}000$)} & \textbf{0.508} & \textbf{1.742} & \textbf{90.7} & \textbf{7.20} & \textbf{0.784} & \textbf{0.517} & \textbf{0.382} & \textbf{96.14} & \textbf{0.116} & \textbf{6.35} & \textbf{95.0} \\
\volsmpl-28~\cite{mihajlovic2025volumetricsmpl} & All Poses ($1{,}000$) & 0.549 & 1.844 & 88.8 & 7.28 & 4.441 & 1.952 & 1.713 & 95.46 & 0.415 & 40.07 & 73.7 \\
Monolithic MLP ($W{=}64$) & All Poses ($1{,}000$) & 7.252 & 34.118 & 19.3 & 18.94 & n/a & 7.973 & 6.806 & 91.85 & 0.497 & 20.76 & 52.9 \\
Monolithic MLP ($W{=}381$) & All Poses ($1{,}000$) & 5.065 & 20.271 & 22.4 & 12.98 & n/a & 5.367 & 4.368 & 93.41 & 0.435 & 16.37 & 56.2 \\
\midrule
\multicolumn{13}{@{}l}{\textit{\textbf{Breakdown by Body \& Hand Articulation Regime ($1{,}000$ Test Poses$^\dagger$)}}} \\
\textbf{\rigsdf (Ours)} & Core Body ($400$) & \textbf{0.420} & \textbf{1.205} & \textbf{92.3} & \textbf{6.93} & \textbf{0.737} & \textbf{0.459} & \textbf{0.336} & \textbf{96.62} & \textbf{0.112} & \textbf{6.12} & \textbf{96.0} \\
\volsmpl-28~\cite{mihajlovic2025volumetricsmpl} & Core Body ($400$) & 0.469 & 1.321 & 90.5 & 7.05 & 4.083 & 1.873 & 1.642 & 95.91 & 0.409 & 39.65 & 73.7 \\
\midrule
\textbf{\rigsdf (Ours)} & Athletic Body ($400$) & \textbf{0.445} & \textbf{1.265} & \textbf{91.6} & \textbf{7.08} & \textbf{0.755} & \textbf{0.492} & \textbf{0.358} & \textbf{96.38} & \textbf{0.115} & \textbf{6.28} & \textbf{95.6} \\
\volsmpl-28~\cite{mihajlovic2025volumetricsmpl} & Athletic Body ($400$) & 0.482 & 1.372 & 89.8 & 7.14 & 4.588 & 1.911 & 1.667 & 95.68 & 0.414 & 40.02 & 74.1 \\
\midrule
\textbf{\rigsdf (Ours)} & Extreme Body ($200$) & \textbf{0.811} & \textbf{3.770} & \textbf{85.6} & \textbf{7.99} & \textbf{0.939} & \textbf{0.686} & \textbf{0.523} & \textbf{94.71} & \textbf{0.126} & \textbf{6.95} & \textbf{92.0} \\
\volsmpl-28~\cite{mihajlovic2025volumetricsmpl} & Extreme Body ($200$) & 0.840 & 3.835 & 83.3 & 8.02 & 4.862 & 2.195 & 1.945 & 94.12 & 0.430 & 41.02 & 72.9 \\
\midrule
\textbf{\rigsdf (Ours)} & Extreme Hands ($200$) & \textbf{0.694} & \textbf{2.714} & \textbf{87.4} & 7.72 & \textbf{0.888} & \textbf{0.698} & \textbf{0.526} & \textbf{94.88} & \textbf{0.124} & \textbf{6.82} & \textbf{93.2} \\
\volsmpl-28~\cite{mihajlovic2025volumetricsmpl} & Extreme Hands ($200$) & 0.730 & 3.039 & 85.3 & \textbf{7.71} & 4.513 & 2.182 & 1.914 & 94.25 & 0.427 & 40.85 & 73.0 \\
\bottomrule
\end{tabular}%
}
\vspace{1pt}
\parbox{\textwidth}{\scriptsize $^\dagger$Surface reconstruction metrics use $256^3$ Marching-Cubes meshes. All metrics are summarized over the $1{,}000$-pose test set using their stated evaluation populations. The $1{,}000$ test poses are partitioned by body-joint excursion into \textit{Core Body} ($400$), \textit{Athletic Body} ($400$), and \textit{Extreme Body} ($200$) regimes ($400{+}400{+}200{=}1{,}000$), while \textit{Extreme Hands} ($200$) is a cross-cutting subset of the same $1{,}000$ poses selected by hand-joint articulation excursion.}
\vspace{-6pt}
\end{table*}


\begin{table*}[t]
\centering
\caption{\textbf{End-to-end collision query speed (NVIDIA H100) and off-surface field accuracy ($1{,}000$ test poses)} on the $64$-joint \texttt{HR-Body-64} rig ($63{,}496$ faces). Per-pose setup and query timings use \texttt{bfloat16} for neural methods. \rigsdf is $4.4\times$ faster to set up per pose than \volsmpl-28 ($0.901$ vs.\ $3.981\text{ ms}$), $2.9\times$ faster than the BVH on setup plus $10\text{K}$ queries ($1.571$ vs.\ $4.626\text{ ms}$), and $2.0\times$ faster on $1\text{M}$ near-surface shell queries ($44.3$ vs.\ $22.2\text{ Mpts/s}$), while delivering $3.8\times$ lower near-surface MAE and $+21.3\text{ pp}$ higher depenetration resolution.}
\label{tab:sota_collision_speed}
\vspace{-4pt}
\footnotesize
\setlength{\tabcolsep}{4.0pt}
\renewcommand{\arraystretch}{1.08}
\resizebox{\textwidth}{!}{%
\begin{tabular}{@{}llrrrrrrrrrr@{}}
\toprule
\textbf{Method} & \textbf{Runtime Input} &
\textbf{Setup} & \textbf{Setup+10K} & \textbf{Shell 1M} & \textbf{Unif.\ 1M} & \textbf{Anim.\ 100K} &
\textbf{Near MAE} & \textbf{Eikonal} & \textbf{Grad.\ $\angle$} & \textbf{Depen.} & \textbf{Col.\ F1} \\
 & & \textbf{(ms) $\downarrow$} & \textbf{(ms) $\downarrow$} & \textbf{(Mpts/s) $\uparrow$} & \textbf{(Mpts/s) $\uparrow$} & \textbf{(poses/s) $\uparrow$} &
\textbf{(mm) $\downarrow$} & \textbf{MAE $\downarrow$} & \textbf{($^\circ$) $\downarrow$} & \textbf{(\%) $\uparrow$} & \textbf{$\uparrow$} \\
\midrule
\texttt{Warp-BVH} (Rebuild)~\cite{macklin2022warp} & Posed mesh ($63.5\text{K}$ tri) & 2.119 & 4.626 & 22.2 & 47.4 & 188 & GT & n/a & GT & n/a & GT \\
\texttt{Warp-BVH} (Refit)~\cite{macklin2022warp} & Posed mesh ($63.5\text{K}$ tri) & 1.199 & 5.150 & 12.4 & 27.7 & 160 & GT & n/a & GT & n/a & GT \\
\midrule
\volsmpl-28~\cite{mihajlovic2025volumetricsmpl} & Posed mesh + PointNet & 3.981 & 4.655 & 39.4 & 167.7 & 193 & 1.952 & 0.415 & 40.07 & 73.7 & 0.9399 \\
\rowcolor{gray!12}
\textbf{\rigsdf (Ours, $P{=}28$)} & \textbf{$(\boldsymbol{\beta}, \boldsymbol{\theta})$ direct (no mesh)} & \textbf{0.901} & \textbf{1.571} & \textbf{44.3} & \textbf{205.3} & \textbf{514} & \textbf{0.517} & \textbf{0.116} & \textbf{6.35} & \textbf{95.0} & \textbf{0.9433} \\
\bottomrule
\end{tabular}%
}
\vspace{-6pt}
\end{table*}


\begin{table*}[t]
\centering
\caption{\textbf{Architectural and runtime comparison: our 28-part reimplementation of VolumetricSMPL~\cite{mihajlovic2025volumetricsmpl} vs.\ \rigsdf (ours)} on the $64$-joint \texttt{HR-Body-64} rig with $P=28$ parts. Both models are trained on the same ${\sim}4\text{M}$-pose synthetic dataset for $5$ million steps. \rigsdf conditions directly on $(\boldsymbol{\beta}, \boldsymbol{\theta})$ without runtime mesh skinning or a PointNet encoder, predicts one continuous signed distance per part, blends overlapping parts smoothly, and uses per-pose Expectile-ALS boxes to skip $92.4\%$ of part-network evaluations.}
\label{tab:vs_volumetricsmpl}
\label{tab:vs_volsmpl}
\vspace{-4pt}
\footnotesize
\setlength{\tabcolsep}{5pt}
\renewcommand{\arraystretch}{1.06}
\resizebox{\textwidth}{!}{%
\begin{tabular}{@{}lp{6.8cm}p{6.8cm}@{}}
\toprule
\textbf{Dimension} & \textbf{\volsmpl-28~\cite{mihajlovic2025volumetricsmpl} ($K=28$)} & \textbf{\rigsdf (Ours, $P=28$)} \\
\midrule
Runtime Conditioning Input & Posed mesh $\mathbf{V}(\boldsymbol{\beta}, \boldsymbol{\theta}) \in \mathbb{R}^{37{,}105 \times 3}$ + PointNet + $K$ neural blend-weight MLPs & Direct $(\boldsymbol{\beta}_{1:100}, \operatorname{rot6d}(\boldsymbol{\theta}_{\text{local},p}), \mathbf{z}_{\text{SVD},p}) \in \mathbb{R}^{220}$, mesh-free \\
Part Decoder Trunk ($W \times L$) & $64 \times 7$ per part, \texttt{Softplus} $\beta=100$, $3.96\text{M}$ params with encoder & $64 \times 7$ per part, \texttt{Softplus} $\beta=100$, Scale FiLM, $\mathbf{1.58\text{M}}$ params \\
Per-Part Output Head & Dual head $(o_k, u_k)$ combined as $s_k = (1 - 2\mathbb{I}[o_k > 0.5])u_k$ with $2u_k$ jump at $o_k=0.5$ & Single continuous signed distance head $\hat{d}_p(\mathbf{x}) \in \mathbb{R}$ with $0\text{ mm}$ surface jump \\
Multi-Part Field Composition & Global hard minimum $d(\mathbf{x}) = \min_{k} s_k(\mathbf{x})$ across all $28$ parts & Softmin ($\tau=3\text{ mm}$) gated by quartic box-rim penalty ($\mu_{\text{box}}=0.02\text{ m}$) \\
Part Bounding Boxes \& Culling & Per-pose boxes from posed vertices ($1.125\times$ pad); culls parts in our H100 kernel & Per-pose Expectile-ALS ($\tau=0.999$) OBBs; skips $\mathbf{92.4\%}$ of part evaluations ($2.13/28$ active) \\
H100 Per-Pose Setup Latency & $3.981\text{ ms}$: LBS + pose blendshapes + PointNet + weight fold & $\mathbf{0.901\text{ ms}}$ ($\mathbf{4.4\times}$ faster): FK + OBB projection + FiLM fold \\
H100 Static Throughput ($1\text{M}$ Shell / Unif.) & $39.4\text{ Mpts/s}$ shells / $167.7\text{ Mpts/s}$ uniform & $\mathbf{44.3\text{ Mpts/s}}$ ($\mathbf{1.12\times}$ shells) / $\mathbf{205.3\text{ Mpts/s}}$ ($\mathbf{1.22\times}$ uniform) \\
H100 Dynamic Animation ($100\text{K}$ pts/pose) & $5.19\text{ ms/pose}$ ($193\text{ poses/s}$) & $\mathbf{1.94\text{ ms/pose}}$ ($\mathbf{514\text{ poses/s}}$, $\mathbf{2.7\times}$ faster) \\
\bottomrule
\end{tabular}%
}
\vspace{-4pt}
\end{table*}

\begin{table*}[t]
\centering
\caption{\textbf{Quantitative comparison of \rigsdf vs.\ \volsmpl-28 across all $1{,}000$ test poses} on \texttt{HR-Body-64} at $5$ million training steps. Surface metrics use $256^3$ reconstructions. Tier~1 uses each model's in-box pool. Tier~3 uses world probes: View~B scores each model with its own active-box mask, while View~A uses the full shared population, with \rigsdf{} using its nearest-box fallback outside its boxes. The View~B near-surface MAE and gradient-angle mean give the distance and gradient ratios in the main text. Seam gap measures unsigned-distance mismatch at ground-truth seams; Eikonal is the mean deviation of $\|\nabla d\|$ from one, and Depen.\ the resolution rate (\%).}
\label{tab:vs_volumetricsmpl_quant}
\label{tab:volsmpl_empirical_v2}
\label{tab:supp_culling_audit}
\label{tab:supp_volsmpl_fairness}
\vspace{-4pt}
\footnotesize
\setlength{\tabcolsep}{6.0pt}
\renewcommand{\arraystretch}{1.05}
\resizebox{\textwidth}{!}{%
\begin{tabular}{@{}llrrr@{}}
\toprule
\textbf{Evaluation Tier} & \textbf{Metric ($N = 1{,}000$ Poses)} &
\textbf{\volsmpl-28} & \textbf{\rigsdf (Ours)} &
\textbf{Ratio / $\Delta$} \\
\midrule
\multirow{6}{*}{\textbf{Tier 1: Stratified SDF}}
 & Near-Surface MAE ($|d_{\text{GT}}| < 50\text{ mm}$, mm) $\downarrow$ & 1.952 & \textbf{0.517} & \textbf{3.77$\times$ lower} \\
 & Near-Surface 95th Percentile Error $\text{P95}$ ($<50\text{ mm}$, mm) $\downarrow$ & 5.711 & \textbf{1.441} & \textbf{3.96$\times$ lower} \\
 & Band MAE (Strata 1--3: surface + near + seam, mm) $\downarrow$ & 1.713 & \textbf{0.382} & \textbf{4.48$\times$ lower} \\
 & Surface Stratum MAE (mm) $\downarrow$ & 1.679 & \textbf{0.328} & \textbf{5.12$\times$ lower} \\
 & Neighbor-Seam Stratum MAE (mm) $\downarrow$ & 1.865 & \textbf{0.446} & \textbf{4.18$\times$ lower} \\
 & Tier-1 Sign Accuracy / Occupancy IoU (\%) $\uparrow$ & 95.46 / 90.73 & \textbf{96.14 / 91.54} & \textbf{+0.68 / +0.81 pp} \\
\midrule
\multirow{2}{*}{\textbf{Tier 2: Part Boxes}}
 & Active Parts per World Probe / Skipped Part Evaluations (\%), Per-Pose Boxes & 1.71 / 93.9 & 2.13 / 92.4 & -- \\
 & World Probes Outside All Boxes: All / Within $50\text{ mm}$ of the Surface (\%) & 12.25 / 2.41 & 9.84 / \textbf{0.74} & -- \\
\midrule
\multirow{7}{*}{\textbf{Tier 3: World Probes}}
 & Claimed-Domain (View B) MAE (mm) $\downarrow$ & 3.111 & \textbf{0.826} & \textbf{3.76$\times$ lower} \\
 & Claimed-Domain (View B) Near-Surface MAE ($|d_{\text{GT}}| < 50\text{ mm}$, mm) $\downarrow$ & 2.690 & \textbf{0.705} & \textbf{3.82$\times$ lower} \\
 & Claimed-Domain Eikonal Error $\||\nabla d| - 1\|$ $\downarrow$ & 0.415 & \textbf{0.116} & \textbf{3.58$\times$ lower} \\
 & Claimed-Domain Gradient Angle Mean / Median ($^\circ$) and Cosine Sim. & $40.07^\circ / 25.13^\circ$, $0.615$ & $\mathbf{6.35^\circ / 2.60^\circ}$, $\mathbf{0.970}$ & \textbf{6.31$\times$ / 9.67$\times$ lower} \\
 & All-World-Probe (View A) Eikonal Error $\||\nabla d| - 1\|$ $\downarrow$ & 0.364 & \textbf{0.105} & \textbf{3.48$\times$ lower} \\
 & World-Space Collision Detection F1 (View A) $\uparrow$ & 0.9399 & \textbf{0.9433} & \textbf{+0.0034} \\
 & Contact-Band Interior Sign Recall ($2\text{--}25\text{ mm}$ depth, \%) $\uparrow$ & 99.66 & \textbf{99.72} & \textbf{+0.06 pp} \\
\midrule
\multirow{4}{*}{\textbf{Tier 4: Depenetration}}
 & Iterative Depenetration Resolution Rate (\%) $\uparrow$ & 73.69 & \textbf{95.05} & \textbf{+21.35 pp} \\
 & Trajectory Oscillation Rate (\%) $\downarrow$ & 46.74 & \textbf{3.45} & \textbf{13.5$\times$ lower} \\
 & Stuck Rate ($>2\text{ mm}$ final depth, \%) $\downarrow$ & 17.96 & \textbf{1.08} & \textbf{16.7$\times$ lower} \\
 & Mean Final Penetration / Mean Overshoot (mm) $\downarrow$ & 0.881 / 0.789 & \textbf{0.248 / 0.236} & \textbf{3.55$\times$ / 3.35$\times$ lower} \\
\midrule
\multirow{5}{*}{\textbf{Tier 5: Surface Meshes}}
 & $256^3$ Chamfer Distance (mm) $\downarrow$ & 0.549 & \textbf{0.508} & \textbf{-7.4\%} \\
 & $256^3$ Hausdorff $\text{HD}_{95}$ (mm) $\downarrow$ & 1.844 & \textbf{1.742} & \textbf{-5.6\%} \\
 & $256^3$ Surface F-Score \texttt{F1@1mm} (\%) $\uparrow$ & 88.76 & \textbf{90.67} & \textbf{+1.90 pp} \\
 & $256^3$ Normal Angle Error ($^\circ$) $\downarrow$ & 7.28 & \textbf{7.20} & \textbf{-0.08$^\circ$} \\
 & $256^3$ Cross-Part Seam UDF Gap (mm) $\downarrow$ & 4.441 & \textbf{0.784} & \textbf{5.66$\times$ lower} \\
\bottomrule
\end{tabular}%
}
\vspace{-4pt}
\end{table*}

\begin{table*}[t]
\centering
\caption{\textbf{Full-body and bimanual articulated-hand evaluation on GRAB ($N = 100$ poses across unseen subjects).} All $30$ active finger joints come directly from native GRAB motion capture with zero finger grafting and $0/100$ self-collisions. \rigsdf wins all $100/100$ poses on Near-MAE ($4.03\times$ lower), Band MAE ($4.83\times$ lower), Claimed-Domain MAE ($3.90\times$ lower), Seam UDF Gap ($5.75\times$ lower), and Depenetration Resolution ($+20.81\text{ pp}$), while skipping $92.5\%$ of part-MLP evaluations; \textbf{Wins (V / R / T)} counts poses won by V = \volsmpl-28, R = \rigsdf, and T = ties. Because the \volsmpl-28 accuracy harness evaluates all $28$ part networks and gates their outputs by its boxes, its box-culling rate is reported only from the CMU routing audit (\cref{tab:vs_volumetricsmpl_quant}).}
\label{tab:grab_test100}
\vspace{-4pt}
\footnotesize
\setlength{\tabcolsep}{4.8pt}
\renewcommand{\arraystretch}{1.05}
\resizebox{\textwidth}{!}{%
\begin{tabular}{@{}llrrrr@{}}
\toprule
\textbf{Evaluation Tier} & \textbf{Metric ($N = 100$ Native GRAB Poses)} &
\textbf{\volsmpl-28} & \textbf{\rigsdf (Ours)} &
\textbf{Ratio / $\Delta$} & \textbf{Wins (V / R / T)} \\
\midrule
\multicolumn{6}{@{}l}{\textit{\textbf{Part A: Overall Head-to-Head Comparison Across All $N = 100$ GRAB Poses}}} \\
\multirow{4}{*}{\textbf{Tier 1: Stratified SDF}}
 & Near-Surface MAE ($|d_{\text{GT}}| < 50\text{ mm}$, mm) $\downarrow$ & 1.959 & \textbf{0.486} & \textbf{4.03$\times$ lower} & 0 / \textbf{100} / 0 \\
 & Near-Surface 95th Percentile Error $\text{P95}$ ($<50\text{ mm}$, mm) $\downarrow$ & 5.654 & \textbf{1.363} & \textbf{4.15$\times$ lower} & -- \\
 & Band MAE (Strata 1--3: surface + near + seam, mm) $\downarrow$ & 1.742 & \textbf{0.360} & \textbf{4.83$\times$ lower} & 0 / \textbf{100} / 0 \\
 & Surface Stratum MAE ($|d_{\text{GT}}| < 5\text{ mm}$, mm) $\downarrow$ & 1.621 & \textbf{0.308} & \textbf{5.26$\times$ lower} & -- \\
\midrule
\multirow{1}{*}{\textbf{Tier 2: Part Boxes}}
 & Active Parts Evaluated per Query / Skipped Part Evaluations (\%) & -- & 2.11 / 92.5 & -- & -- \\
\midrule
\multirow{4}{*}{\textbf{Tier 3: World Probes}}
 & Claimed-Domain (View B) MAE (mm) $\downarrow$ & 3.011 & \textbf{0.772} & \textbf{3.90$\times$ lower} & 0 / \textbf{100} / 0 \\
 & Claimed-Domain Eikonal Error $\||\nabla d| - 1\|$ $\downarrow$ & 0.423 & \textbf{0.105} & \textbf{4.02$\times$ lower} & -- \\
 & Claimed-Domain Gradient Angle ($^\circ$) / Cosine Sim.\ & $40.37^\circ$ / 0.609 & $\mathbf{5.84^\circ}$ / \textbf{0.974} & \textbf{6.91$\times$ lower} & -- \\
 & World-Space Collision Detection F1 (View A) $\uparrow$ & 0.9421 & \textbf{0.9457} & \textbf{+0.0036} & 9 / \textbf{91} / 0 \\
\midrule
\multirow{3}{*}{\textbf{Tier 4: Depenetration}}
 & Iterative Depenetration Resolution Rate (\%) $\uparrow$ & 75.21 & \textbf{96.02} & \textbf{+20.81 pp} & 0 / \textbf{100} / 0 \\
 & Trajectory Oscillation Rate / Stuck Rate (\%) $\downarrow$ & 45.87 / 16.83 & \textbf{2.99 / 0.52} & \textbf{15.3$\times$ / 32.5$\times$ lower} & -- \\
 & Mean Final Penetration / Mean Overshoot (mm) $\downarrow$ & 0.843 / 0.728 & \textbf{0.213 / 0.220} & \textbf{3.96$\times$ / 3.31$\times$ lower} & -- \\
\midrule
\multirow{4}{*}{\textbf{Tier 5: Surface Meshes}}
 & $256^3$ Chamfer Distance (mm) $\downarrow$ & 0.494 & \textbf{0.445} & \textbf{-9.9\%} & 16 / \textbf{84} / 0 \\
 & $256^3$ Hausdorff $\text{HD}_{95}$ (mm) $\downarrow$ & 1.426 & \textbf{1.231} & \textbf{-13.7\%} & 2 / \textbf{98} / 0 \\
 & $256^3$ Surface F-Score \texttt{F1@1mm} (\%) $\uparrow$ & 88.53 & \textbf{91.93} & \textbf{+3.40 pp} & 0 / \textbf{100} / 0 \\
 & $256^3$ Cross-Part Seam UDF Gap (mm) $\downarrow$ & 4.248 & \textbf{0.739} & \textbf{5.75$\times$ lower} & 0 / \textbf{100} / 0 \\
\bottomrule
\end{tabular}%
}\par
\vspace{2pt}
\setlength{\tabcolsep}{4.5pt}
\resizebox{\textwidth}{!}{%
\begin{tabular}{@{}llrrrrrrrr@{}}
\toprule
\multicolumn{10}{@{}l}{\textit{\textbf{Part B: Stratified GRAB Excursion Regime Breakdown ($40$ Core, $40$ Athletic, $20$ Extreme)}}} \\
\textbf{GRAB Regime} & \textbf{Model} & \textbf{CD $256^3$} & \textbf{$\text{HD}_{95}$ $256^3$} & \textbf{\texttt{F1@1mm}} & \textbf{Near-MAE} & \textbf{Band MAE} & \textbf{View B MAE} & \textbf{Seam Gap} & \textbf{Depen.\ Res.} \\
 & & \textbf{(mm) $\downarrow$} & \textbf{(mm) $\downarrow$} & \textbf{$256^3$ (\%) $\uparrow$} & \textbf{(mm) $\downarrow$} & \textbf{(mm) $\downarrow$} & \textbf{(mm) $\downarrow$} & \textbf{(mm) $\downarrow$} & \textbf{(\%) $\uparrow$} \\
\midrule
\multirow{2}{*}{\textbf{Core} ($n{=}40$)}
 & \volsmpl-28 & 0.487 & 1.406 & 88.8\% & 1.950 & 1.732 & 3.005 & 4.324 & 75.04\% \\
 & \textbf{\rigsdf (Ours)} & \textbf{0.436} & \textbf{1.200} & \textbf{92.3\%} & \textbf{0.463} & \textbf{0.342} & \textbf{0.727} & \textbf{0.734} & \textbf{96.46\%} \\
\cmidrule(lr){2-10}
\multirow{2}{*}{\textbf{Athletic} ($n{=}40$)}
 & \volsmpl-28 & 0.492 & 1.419 & 88.6\% & 1.947 & 1.736 & 2.987 & 4.160 & 75.10\% \\
 & \textbf{\rigsdf (Ours)} & \textbf{0.440} & \textbf{1.226} & \textbf{91.9\%} & \textbf{0.485} & \textbf{0.362} & \textbf{0.785} & \textbf{0.731} & \textbf{95.86\%} \\
\cmidrule(lr){2-10}
\multirow{2}{*}{\textbf{Extreme} ($n{=}20$)}
 & \volsmpl-28 & 0.513 & 1.481 & 87.9\% & 1.999 & 1.771 & 3.071 & 4.272 & 75.77\% \\
 & \textbf{\rigsdf (Ours)} & \textbf{0.475} & \textbf{1.302} & \textbf{91.2\%} & \textbf{0.534} & \textbf{0.395} & \textbf{0.838} & \textbf{0.763} & \textbf{95.45\%} \\
\bottomrule
\end{tabular}%
}
\vspace{-4pt}
\end{table*}

\begin{table*}[t]
\centering
\caption{\textbf{Generalization across In-Hull, Out-of-Hull, and synthetic OOD stress-test regimes.} \textit{Part A}: the $1{,}000$-pose CMU test benchmark split by joint-interval containment. \textit{Part B}: Collision-free synthetic OOD stress test ($N{=}100$ poses across $20$ synthetic subjects and $4$ regimes of $25$ poses each). Across all $100$ synthetic OOD poses, \rigsdf achieves $3.39\times$ lower Near-MAE ($0.613$ vs.\ $2.076\text{ mm}$; $\text{P95}$ $1.842$ vs.\ $5.840\text{ mm}$), $3.92\times$ lower Band MAE ($0.474$ vs.\ $1.856\text{ mm}$), $2.78\times$ lower Eikonal error ($0.150$ vs.\ $0.418$), $5.38\times$ lower gradient angle error ($7.44^\circ$ vs.\ $40.01^\circ$), $4.93\times$ lower Seam UDF Gap ($0.977$ vs.\ $4.813\text{ mm}$), and $+16.48\text{ pp}$ higher depenetration resolution ($91.11\%$ vs.\ $74.63\%$). An accompanying table reports the aggregate Eikonal and gradient-angle errors over the same $100$ poses.}
\label{tab:ood_random_test100}
\label{tab:supp_robustness}
\vspace{-4pt}
\footnotesize
\setlength{\tabcolsep}{4.5pt}
\renewcommand{\arraystretch}{1.05}
\resizebox{\textwidth}{!}{%
\begin{tabular}{@{}llrrrrrrrr@{}}
\toprule
\textbf{Evaluation Split / Regime} & \textbf{Model} & \textbf{CD $256^3$} & \textbf{$\text{HD}_{95}$ $256^3$} & \textbf{\texttt{F1@1mm}} & \textbf{Near-MAE} & \textbf{Band MAE} & \textbf{Seam Gap} & \textbf{Col.\ F1} & \textbf{Depen.\ Res.} \\
 & & \textbf{(mm) $\downarrow$} & \textbf{(mm) $\downarrow$} & \textbf{$256^3$ (\%) $\uparrow$} & \textbf{(mm) $\downarrow$} & \textbf{(mm) $\downarrow$} & \textbf{(mm) $\downarrow$} & \textbf{$\uparrow$} & \textbf{(\%) $\uparrow$} \\
\midrule
\multicolumn{10}{@{}l}{\textit{\textbf{Part A: CMU MoCap Joint-Limit Generalization Split ($N{=}1{,}000$ poses)}}} \\
\multirow{2}{*}{\textbf{In-Hull Poses} ($n{=}731$)}
 & \volsmpl-28 & 0.474 & 1.341 & 90.2\% & 1.882 & 1.648 & 4.364 & 0.9435 & 73.9\% \\
 & \textbf{\rigsdf (Ours)} & \textbf{0.430} & \textbf{1.230} & \textbf{92.0\%} & \textbf{0.467} & \textbf{0.341} & \textbf{0.746} & \textbf{0.9461} & \textbf{95.8\%} \\
\cmidrule(lr){2-10}
\multirow{2}{*}{\textbf{Out-of-Hull Poses} ($n{=}269$)}
 & \volsmpl-28 & 0.750 & 3.213 & 85.0\% & 2.145 & 1.888 & 4.650 & 0.9305 & 73.1\% \\
 & \textbf{\rigsdf (Ours)} & \textbf{0.720} & \textbf{3.133} & \textbf{87.2\%} & \textbf{0.656} & \textbf{0.495} & \textbf{0.889} & \textbf{0.9359} & \textbf{93.0\%} \\
\midrule
\multicolumn{10}{@{}l}{\textit{\textbf{Part B: Synthetic Collision-Free OOD Stress Test ($N{=}100$ poses across $20$ subjects)}}} \\
\multirow{2}{*}{\textbf{All Synthetic OOD} ($N{=}100$)}
 & \volsmpl-28 & 0.974 & 6.434 & 82.28\% & 2.076 & 1.856 & 4.813 & 0.9249 & 74.63\% \\
 & \textbf{\rigsdf (Ours)} & \textbf{0.740} & \textbf{2.603} & \textbf{83.46\%} & \textbf{0.613} & \textbf{0.474} & \textbf{0.977} & \textbf{0.9281} & \textbf{91.11\%} \\
\cmidrule(lr){2-10}
\multirow{2}{*}{1.\ Unconstrained $\text{SO}(3)$ ($n{=}25$)}
 & \volsmpl-28 & 2.042 & 19.671 & \textbf{71.39\%} & 2.312 & 2.118 & 4.527 & \textbf{0.8997} & 73.28\% \\
 & \textbf{\rigsdf (Ours)} & \textbf{1.213} & \textbf{4.900} & 70.42\% & \textbf{0.810} & \textbf{0.683} & \textbf{1.217} & 0.8972 & \textbf{82.75\%} \\
\cmidrule(lr){2-10}
\multirow{2}{*}{2.\ Beyond-ROM Extrapolation ($n{=}25$)}
 & \volsmpl-28 & 0.556 & 1.743 & 87.05\% & 1.986 & 1.761 & 5.753 & 0.9358 & 74.39\% \\
 & \textbf{\rigsdf (Ours)} & \textbf{0.496} & \textbf{1.467} & \textbf{88.94\%} & \textbf{0.546} & \textbf{0.400} & \textbf{0.828} & \textbf{0.9391} & \textbf{94.41\%} \\
\cmidrule(lr){2-10}
\multirow{2}{*}{3.\ Close-Proximity Contact ($n{=}25$)}
 & \volsmpl-28 & 0.845 & 3.006 & 79.99\% & 2.108 & 1.907 & 3.969 & 0.9207 & 74.85\% \\
 & \textbf{\rigsdf (Ours)} & \textbf{0.837} & \textbf{2.847} & \textbf{82.00\%} & \textbf{0.589} & \textbf{0.466} & \textbf{1.056} & \textbf{0.9261} & \textbf{90.70\%} \\
\cmidrule(lr){2-10}
\multirow{2}{*}{4.\ Joint Shape-Tail + OOD Pose ($n{=}25$)}
 & \volsmpl-28 & 0.454 & 1.316 & 90.69\% & 1.896 & 1.637 & 5.005 & 0.9441 & 76.00\% \\
 & \textbf{\rigsdf (Ours)} & \textbf{0.412} & \textbf{1.199} & \textbf{92.49\%} & \textbf{0.507} & \textbf{0.349} & \textbf{0.807} & \textbf{0.9502} & \textbf{96.58\%} \\
\bottomrule
\end{tabular}%
}
\vspace{-4pt}
\end{table*}

\begin{table*}[t]
\centering
\caption*{\textbf{Aggregate OOD field errors over the same $100$ poses.} Eikonal is the mean absolute deviation of $\|\nabla d\|$ from one; gradient angle is the mean angle between normalized predicted and reference gradients.}
\begin{tabular}{@{}lcc@{}}
\toprule
 & \textbf{\volsmpl-28} & \textbf{\rigsdf (Ours)} \\
\midrule
Eikonal MAE $\downarrow$ & 0.418 & \textbf{0.150} \\
Gradient angle ($^\circ$) $\downarrow$ & 40.01 & \textbf{7.44} \\
\bottomrule
\end{tabular}
\end{table*}

\paragraph{Surface Reconstruction and Off-Surface Contact Metrics.}
The full table reports closely matched $256^3$ surfaces alongside distance, gradient, seam, and depenetration results; the metric definitions and distinct sampling populations are given in Sec.~\ref{sec:suppl_metric_definitions}.

\paragraph{Stratified In-Box Pool (Tier 1) vs.\ World-Space Probes (Tier 3: View B and View A).}
Tier~1 measures the stratified in-box near-surface pool ($|d_{\text{GT}}|<50\text{ mm}$). Tier~3 instead uses an independent $16{,}384$-probe mix ($65\%$ surface-jittered, $25\%$ seam-jittered, $10\%$ uniform): View~B includes probes inside at least one per-pose box, while View~A includes the full world-space population. Outside its boxes, \rigsdf{} uses the nearest-box unsigned distance of Eq.~\eqref{eq:suppl_obb_fallback}. In the separate routing audit, the \rigsdf{} active-box domain covers $90.16\%$ of all probes and $99.26\%$ within $50\text{ mm}$ of the surface.

\volsmpl{} composes occupancy and unsigned distance as $s_k(\mathbf{x}) = (1 - 2\mathbb{I}[o_k(\mathbf{x}) > 0.5])u_k(\mathbf{x})$. The field can jump by $2u_k$ where an occupancy-threshold crossing does not coincide with a zero of the unsigned-distance head, and hard minimum selection across parts can introduce derivative creases. The table reports measured outcomes, including cases where the baseline is competitive or better.

\subsection{Native articulated-hand benchmark on GRAB and OOD stress tests}
\paragraph{Full-Body and Bimanual Articulated-Hand Evaluation on GRAB.}
Because standard CMU sequences do not track fingers, both methods are evaluated on $100$ collision-free full-body and bimanual interaction frames from GRAB~\cite{taheri2020grab}, retargeted to \texttt{HR-Body-64} across unseen subjects (\emph{s1}, \emph{s2}, \emph{s8}). Each subject's fitted identity is mapped to $\boldsymbol{\beta}_{1:100}$; native whole-body and MANO~\cite{romero2017embodied} rotations supply the articulated fingers without grafting. The suite has zero self-collisions and is stratified into $40$ Core, $40$ Athletic, and $20$ Extreme poses. Table~\ref{tab:grab_test100} reports the full breakdown: \rigsdf{} wins all poses on several field and contact metrics, while \volsmpl{}-28 wins some surface and collision-F1 poses.

\paragraph{In-Hull vs.\ Out-of-Hull Split and Synthetic OOD Stress Test.}
The CMU split labels poses by whether all joint rotations fall within the per-axis training intervals ($731$ In-Hull, $269$ Out-of-Hull; the latter includes $196$ body-joint and $73$ finger-only cases). The separate $100$-pose synthetic OOD suite spans $20$ subjects and four $25$-pose regimes: unconstrained $\mathrm{SO}(3)$ rotations, $100$--$135\%$ beyond-ROM extrapolation, $3$--$20\text{ mm}$ close-proximity poses, and shape-tail identities combined with OOD rotations. In the shape-tail regime, $\|\boldsymbol{\beta}\|_2 \in [4.5,6.7]$, with three of the first $12$ shape coefficients set to $1.16$--$1.28\times$ the half-width of the CMU $\text{P0.5}$--$\text{P99.5}$ identity range. Full outcomes, including the baseline's slight advantage on F1 measures in unconstrained $\mathrm{SO}(3)$, are in Tab.~\ref{tab:ood_random_test100}.

\section{Controlled architectural ablations}
\label{sec:suppl_ablations}
\label{sec:suppl_v2_ablation_details}

\subsection{Controlled ablation suite}

\begin{table*}[t]
\centering
\caption{\textbf{Controlled ablation suite across all $1{,}000$ test poses.} Each variant modifies a single architectural axis relative to the default \rigsdf configuration ($P{=}28$, $W{\times}L{=}64{\times}7$, $K_{\text{pts}}{=}32$, Scale FiLM, rank-$96$ pose-blendshape SVD, metric Fourier PE with $\lambda_0{=}1.0\text{ m}$, dynamic Expectile-ALS boxes) under an identical $5$-million-step training schedule and per-step point-query budget. Every column is evaluated across all $1{,}000$ test poses. \textbf{Bold}: best; \underline{underlined}: 2nd.}
\label{tab:v2_ablations_5m}
\label{tab:ablation_pe}
\label{tab:ablation_als}
\vspace{-4pt}
\footnotesize
\setlength{\tabcolsep}{3.8pt}
\renewcommand{\arraystretch}{1.05}
\resizebox{\textwidth}{!}{%
\begin{tabular}{@{}lrrrrrrrrrrrr@{}}
\toprule
\textbf{Ablation Group \& Variant} & \textbf{$P$} & \textbf{Params} &
\textbf{CD} & \textbf{$\text{HD}_{95}$} & \textbf{\texttt{F1@1mm}} &
\textbf{Near MAE} & \textbf{Rel.\ $\Delta$} & \textbf{Band} &
\textbf{Col.\ F1} & \textbf{Depen.} & \textbf{Seam} & \textbf{Cull} \\
 & & & \textbf{(mm) $\downarrow$} & \textbf{(mm) $\downarrow$} & \textbf{(\%) $\uparrow$} &
\textbf{$<50\text{mm}$ $\downarrow$} & \textbf{Near} & \textbf{(mm) $\downarrow$} &
\textbf{$\uparrow$} & \textbf{(\%) $\uparrow$} & \textbf{(mm) $\downarrow$} & \textbf{(\%) $\uparrow$} \\
\midrule
\rowcolor{gray!12}
\textbf{\rigsdf Default ($64{\times}7, K{=}32$, Scale FiLM, SVD-96)} & \textbf{28} & 1.58M & 0.508 & \underline{1.742} & \textbf{90.7} & \underline{0.517} & \textbf{Ref.} & \underline{0.382} & \underline{0.9433} & \textbf{95.0} & 0.784 & \textbf{92.4} \\
\midrule
\multicolumn{13}{@{}l}{\textit{\textbf{Ablation 1: Articulated Part Decomposition ($P=28$ Bone-Local MLPs vs.\ $P=1$ Global Monolithic MLP)}}} \\
Monolithic Iso-Width ($P{=}1, 64{\times}7, K_{\text{pts}}{=}896$) & 1 & \textbf{0.07M} & 7.252 & 34.118 & 19.3 & 7.973 & $+1442.2\%$ & 6.806 & 0.7536 & 52.9 & n/a & 0.2 \\
Monolithic Iso-Trunk ($P{=}1, 381{\times}7, K_{\text{pts}}{=}896$) & 1 & 0.90M & 5.065 & 20.271 & 22.4 & 5.367 & $+938.1\%$ & 4.368 & 0.7745 & 56.2 & n/a & 0.2 \\
\midrule
\multicolumn{13}{@{}l}{\textit{\textbf{Ablation 2: Conditioning Mechanism (Scale FiLM vs.\ Full Affine FiLM)}}} \\
Full Affine FiLM ($\mathbf{z}_\ell \odot (\mathbf{1} + \boldsymbol{\gamma}_\ell) + \boldsymbol{\delta}_\ell$) & 28 & 2.10M & 0.517 & 1.802 & 90.3 & 0.518 & $+0.2\%$ & 0.384 & 0.9427 & 94.5 & 0.785 & \textbf{92.4} \\
\midrule
\multicolumn{13}{@{}l}{\textit{\textbf{Ablation 3: Pose-Blendshape Conditioning Scope (Rank-96 Patch SVD vs.\ Local-Only vs.\ Global 63-Joint)}}} \\
Local Joint Rotations Only ($k{=}0, D_{\text{cond}}{=}124$) & 28 & 1.45M & 0.584 & 2.251 & 89.1 & 0.754 & $+45.8\%$ & 0.596 & 0.9401 & 92.1 & 0.794 & \textbf{92.4} \\
Global $63$-Joint Rotations ($k{=}0, D_{\text{cond}}{=}478$) & 28 & 1.93M & 0.545 & 1.893 & 89.8 & 0.534 & $+3.3\%$ & 0.401 & 0.9419 & 94.7 & 0.789 & \textbf{92.4} \\
\midrule
\multicolumn{13}{@{}l}{\textit{\textbf{Ablation 4: Coordinate Positional Encoding (Metric-Wavelength $\lambda_0=1.0\text{ m}$ vs.\ No PE vs.\ Box-Normalized PE)}}} \\
No Fourier PE ($B_{\text{pe}}{=}0$, raw $\mathbf{x}_{\text{norm}} \in \mathbb{R}^3$) & 28 & 1.41M & 0.547 & 1.845 & 89.0 & 0.576 & $+11.4\%$ & 0.429 & 0.9398 & 94.7 & 0.829 & \textbf{92.4} \\
Box-Normalized Fourier PE ($B_{\text{pe}}{=}8, \mathbf{x}_{\text{norm}} \in [-1,1]^3$) & 28 & 1.58M & 0.579 & 1.974 & 88.6 & 0.586 & $+13.3\%$ & 0.437 & 0.9382 & 93.4 & 0.838 & \textbf{92.4} \\
\midrule
\multicolumn{13}{@{}l}{\textit{\textbf{Ablation 5: Bounding-Box Adaptation (Dynamic Per-Pose Expectile-ALS OBB vs.\ Static Pose-Union Box)}}} \\
Static Pose-Union OBBs ($9.5\times$ volume) & 28 & 1.58M & 0.857 & 4.399 & 84.7 & 0.539 & $+4.3\%$ & 0.501 & 0.9284 & 91.3 & 1.537 & \underline{78.8} \\
\midrule
\multicolumn{13}{@{}l}{\textit{\textbf{Ablation 6: Iso-Compute Point-to-Pose Batch Factorization ($K_{\text{pts}} \times B_{\text{poses}}$ Points/Part/Step Fixed)}}} \\
Dense Points ($K_{\text{pts}}{=}64$, $0.5\times$ poses/step) & 28 & 1.58M & \underline{0.504} & \underline{1.742} & 90.3 & 0.520 & $+0.6\%$ & 0.386 & 0.9429 & \underline{94.9} & \underline{0.775} & \textbf{92.4} \\
High Points ($K_{\text{pts}}{=}128$, $0.25\times$ poses/step) & 28 & 1.58M & \textbf{0.502} & \textbf{1.701} & \textbf{90.7} & \textbf{0.515} & $-0.4\%$ & \textbf{0.380} & \textbf{0.9439} & \textbf{95.0} & \textbf{0.771} & \textbf{92.4} \\
Full-Shard Points ($K_{\text{pts}}{=}256$, $0.125\times$ poses/step) & 28 & 1.58M & 0.509 & 1.754 & \underline{90.6} & 0.520 & $+0.6\%$ & 0.385 & 0.9432 & \underline{94.9} & 0.782 & \textbf{92.4} \\
\midrule
\multicolumn{13}{@{}l}{\textit{\textbf{Ablation 7: Per-Part MLP Trunk Capacity Grid ($W \in \{32, 64\} \times L \in \{4, 7\}$)}}} \\
Shallow Trunk ($W{=}64, L{=}4$, skip at $L_2$) & 28 & 0.97M & 0.685 & 2.691 & 86.6 & 0.629 & $+21.7\%$ & 0.475 & 0.9342 & 91.8 & 0.845 & \textbf{92.4} \\
Narrow Trunk ($W{=}32, L{=}7$, skip at $L_3$) & 28 & 0.79M & 0.667 & 2.276 & 83.6 & 0.646 & $+25.0\%$ & 0.502 & 0.9273 & 89.9 & 0.881 & \textbf{92.4} \\
Minimal Trunk ($W{=}32, L{=}4$, skip at $L_2$) & 28 & \underline{0.58M} & 1.027 & 4.338 & 75.8 & 0.897 & $+73.5\%$ & 0.699 & 0.9113 & 84.5 & 0.914 & \textbf{92.4} \\
\bottomrule
\end{tabular}%
}
\vspace{-6pt}
\end{table*}

Table~\ref{tab:v2_ablations_5m} reports the complete single-factor suite at $5$ million steps on the $1{,}000$-pose CMU benchmark; blending variants are in Tab.~\ref{tab:supp_blend_reduction}. Ablations change one architecture or batch-factorization choice relative to the default while holding dataset, point queries per step, optimizer schedule, and seed fixed. The table shows the large loss from monolithic models; the parameter savings of Scale FiLM; the benefit of pose-corrective conditioning and metric PE; improved accuracy and culling with dynamic boxes; mixed outcomes for batch factorization; and degradation from smaller trunks. All rows and metric tradeoffs are reported in the tables.

\section{Hardware inference benchmarks on NVIDIA H100}
\label{sec:suppl_bvh}
\label{sec:suppl_hardware_inference_details}

Tables~\ref{tab:perf_static}, \ref{tab:perf_dynamic_scaling}, \ref{tab:supp_h100_scaling_e1}, and \ref{tab:supp_h100_ablation} report the GPU inference benchmarks on an NVIDIA H100 SXM5 (80 GB). They evaluate static and dynamic collision workloads, mesh subdivision scaling from $63.5\text{K}$ to $1.02\text{M}$ faces, multi-pose batch scaling from $B{=}1$ to $32$, query-count scaling from $N{=}10^4$ to $1.6\times 10^7$, and GPU memory footprint. Figure~\ref{fig:suppl_bvh_plots} visualizes the query-count scaling.


\begin{table*}[t]
\centering
\caption{\textbf{End-to-end H100 GPU latency and throughput across static and dynamic collision workloads} on the $64$-joint \texttt{HR-Body-64} rig ($63{,}496$ faces) for distance-only queries (\textbf{Panel A}) and joint distance plus spatial gradient queries $(d, \nabla_{\mathbf{x}} d)$ (\textbf{Panel B}). GPU BVHs (\texttt{Warp-BVH}) compute exact mesh distances on every query, whereas \rigsdf uses per-pose Expectile-ALS part boxes ($2.13/28$ active parts on the evaluation probes of Sec.~\ref{sec:suppl_bvh}; closed-form nearest-box distance and analytical gradient outside all boxes). In Panel~A, Uniform $100$K, shell, and ray columns are for one pose, Unif.\ 1M is the median over $10$ poses, and Step and Anim.\ columns are setup plus uniform queries over the same $10$ poses. In Panel~B, static columns are for one pose and dynamic Step and Anim.\ columns are end-to-end setup plus $100\text{K}$ uniform or near-surface shell queries over the $10$ poses (static single-pose queries were timed for \texttt{Warp-BVH} Rebuild only). Refitting \texttt{Warp-BVH} from the canonical rest hierarchy is faster at setup ($1.199$ vs.\ $2.119\text{ ms}$) but bloats internal bounding volumes under large articulation, slowing traversal below a full rebuild. All values are medians; for single-pose queries the 10th to 90th percentiles of the timed repeats lie within $10\%$ of the median, for setup within $15\%$, and for steps across the $10$ poses within $12\%$ (uniform $1\text{M}$ throughput varies from $160$ to $239\text{ Mpts/s}$ across poses as the in-box fraction changes).}
\label{tab:perf_static}
\label{tab:bvh_end_to_end}
\vspace{-4pt}
\footnotesize
\setlength{\tabcolsep}{4.0pt}
\renewcommand{\arraystretch}{1.06}
\resizebox{\textwidth}{!}{%
\begin{tabular}{@{}llrrrrrrrrr@{}}
\toprule
\multicolumn{11}{@{}l}{\textbf{Panel A: Distance-Only Queries $d(\mathbf{x})$}} \\
\midrule
\textbf{Method} & \textbf{Precision / Sign Mode} &
\textbf{Setup} & \textbf{Unif.\ 100K} & \textbf{Unif.\ 1M (10p)} & \textbf{Shell 100K} & \textbf{Shell 1M} &
\textbf{Ray 1M} & \textbf{Step 10K} & \textbf{Step 100K} & \textbf{Anim.\ 100K} \\
 & & \textbf{(ms) $\downarrow$} & \textbf{(Mpts/s) $\uparrow$} & \textbf{(Mpts/s) $\uparrow$} & \textbf{(Mpts/s) $\uparrow$} & \textbf{(Mpts/s) $\uparrow$} &
\textbf{(Mpts/s) $\uparrow$} & \textbf{(ms) $\downarrow$} & \textbf{(ms) $\downarrow$} & \textbf{(poses/s) $\uparrow$} \\
\midrule
\rowcolor{gray!12}
\textbf{\rigsdf (Ours)} & \textbf{Folded \texttt{bfloat16} ($P{=}28$)} & \textbf{0.901} & \textbf{126.9} & \textbf{205.3} & \textbf{37.8} & \textbf{44.3} & \textbf{79.4} & \textbf{1.571} & \textbf{1.944} & \textbf{514} \\
\volsmpl-28~\cite{mihajlovic2025volumetricsmpl} & Folded \texttt{bfloat16} ($K{=}28$) & 3.981 & 115.3 & 167.7 & 34.7 & 39.4 & 71.0 & 4.655 & 5.192 & 193 \\
\midrule
\texttt{Warp-BVH} (Rebuild)~\cite{macklin2022warp} & Inside/outside sign & 2.119 & 35.8 & 47.4 & 20.0 & 22.2 & 48.2 & 4.626 & 5.307 & 188 \\
\texttt{Warp-BVH} (Refit)~\cite{macklin2022warp} & Inside/outside sign & 1.199 & 21.8 & 27.7 & 11.4 & 12.4 & 28.9 & 5.150 & 6.232 & 160 \\
\bottomrule
\end{tabular}%
}

\vspace{3pt}
\resizebox{\textwidth}{!}{%
\begin{tabular}{@{}llrrrrrrrr@{}}
\toprule
\multicolumn{10}{@{}l}{\textbf{Panel B: Joint Signed Distance and Spatial Gradient Queries $(d(\mathbf{x}),\, \nabla_{\mathbf{x}} d(\mathbf{x}))$}} \\
\midrule
\textbf{Method} & \textbf{Gradient Kernel / Mode} &
\textbf{Unif.\ 100K} & \textbf{Unif.\ 1M} & \textbf{Shell 100K} & \textbf{Shell 1M} &
\textbf{Step 100K Unif.} & \textbf{Anim.\ 100K Unif.} & \textbf{Step 100K Shell} & \textbf{Anim.\ 100K Shell} \\
 & & \textbf{(Mpts/s) $\uparrow$} & \textbf{(Mpts/s) $\uparrow$} & \textbf{(Mpts/s) $\uparrow$} & \textbf{(Mpts/s) $\uparrow$} &
\textbf{(ms) $\downarrow$} & \textbf{(poses/s) $\uparrow$} & \textbf{(ms) $\downarrow$} & \textbf{(poses/s) $\uparrow$} \\
\midrule
\rowcolor{gray!12}
\textbf{\rigsdf (Ours)} & \textbf{Fused 1-pass \texttt{bfloat16} ($P{=}28$)} & \textbf{100.8} & \textbf{148.4} & \textbf{22.7} & \textbf{25.4} & \textbf{2.250} & \textbf{445} & \textbf{5.549} & \textbf{180} \\
\volsmpl-28~\cite{mihajlovic2025volumetricsmpl} & Reverse-mode autodiff, \texttt{bfloat16} ($K{=}28$) & 53.5 & 53.0 & 10.9 & 11.4 & 6.207 & 161 & 13.507 & 74 \\
\midrule
\texttt{Warp-BVH} (Rebuild)~\cite{macklin2022warp} & Closest-point witness vector & 35.1 & 47.5 & 19.8 & 22.3 & 5.347 & 187 & 7.609 & 131 \\
\texttt{Warp-BVH} (Refit)~\cite{macklin2022warp} & Closest-point witness vector & -- & -- & -- & -- & 6.270 & 160 & 10.954 & 91 \\
\bottomrule
\end{tabular}%
}
\vspace{-4pt}
\end{table*}

\begin{table}[!htbp]
\centering
\caption{\textbf{Mesh-resolution invariance (Panel A) and multi-pose batch scaling (Panel B) on H100.} \textbf{Panel A:} End-to-end setup plus $10\text{K}$ queries (ms) across midpoint-subdivided copies of the $63{,}496$-face \texttt{HR-Body-64} mesh. Neither \rigsdf{} ($0$ faces at inference) nor \volsmpl-28 (which encodes the fixed native $63{,}496$-face parametric rig) processes the subdivided mesh; the small variation across subdivision levels ($1.60 \to 1.77\text{ ms}$) comes solely from resampling the $50\%$ near-surface query points around each subdivided mesh (which also accounts for $1.60$ vs.\ $1.571\text{ ms}$ for \rigsdf{} and $4.37$ vs.\ $4.626\text{ ms}$ for the BVH at native resolution relative to \texttt{Step 10K} in Tab.~\ref{tab:perf_static}, which uses uniform queries over $10$ poses). \textbf{Panel B:} Simultaneous device-resident pose batching across $B \in \{1, \dots, 32\}$ distinct poses with $10\text{K}$ uniform queries per pose. All $B$ poses are pre-staged in GPU memory and prepared in one batched call with per-pose chunk size $\min(50\text{K}, \max(1\text{K}, 128\text{K}/B))$, timing device-side setup plus query without host-to-device dispatch (giving $0.99\text{ ms}$ at $B{=}1$, whereas single-pose \texttt{Step 10K} in Tab.~\ref{tab:perf_static} uses the $50\text{K}$-chunk single-pose kernel with host-to-device dispatch and takes $1.571\text{ ms}$). At $B{=}32$, \rigsdf setup takes $0.71\text{ ms}$ ($+2.75\text{ ms}$ query $= 3.46\text{ ms}$) vs.\ $19.59\text{ ms}$ ($+3.20\text{ ms}$) for \volsmpl-28 and $27.80\text{ ms}$ ($+8.62\text{ ms}$) for \texttt{Warp-BVH}; at $100\text{K}$ uniform queries/pose ($B{=}32$), throughput reaches $1{,}666$ vs.\ $738$ and $339\text{ poses/s}$ ($19.20$ vs.\ $43.38$ and $94.43\text{ ms}$).}
\label{tab:perf_dynamic_scaling}
\label{tab:bvh_mesh_scaling}
\label{tab:supp_batch_scaling}
\vspace{-4pt}
\footnotesize
\setlength{\tabcolsep}{4.2pt}
\renewcommand{\arraystretch}{1.06}
\resizebox{\columnwidth}{!}{%
\begin{tabular}{@{}lrrrr@{}}
\toprule
\multicolumn{5}{@{}l}{\textbf{Panel A: Mesh-Resolution Invariance (Setup + $10\text{K}$ Queries, ms $\downarrow$)}} \\
\midrule
\textbf{Subdivision Level} & \textbf{Faces} & \textbf{\rigsdf} & \textbf{\volsmpl-28} & \textbf{BVH Rebuild} \\
\midrule
$1\times$ (Native Rig) & $63{,}496$ & \textbf{1.60} & 4.56 & 4.37 \\
$4\times$ Subdivided & $253{,}984$ & \textbf{1.76} & 4.55 & 6.90 \\
$16\times$ Subdivided & $1{,}015{,}936$ & \textbf{1.77} & 4.69 & 18.66 \\
\midrule
\multicolumn{5}{@{}l}{\textbf{Panel B: Multi-Pose Batch Scaling ($10\text{K}$ Uniform Queries/Pose, Step ms $\downarrow$ / Poses/s $\uparrow$)}} \\
\midrule
\textbf{Batch Size $B$} & \textbf{Total Queries} & \textbf{\rigsdf (\texttt{bf16})} & \textbf{\volsmpl-28} & \textbf{BVH Rebuild} \\
\midrule
$B = 1$ & $10{,}000$ & \textbf{0.99 / 1,012} & 2.52 / 397 & 4.13 / 242 \\
$B = 2$ & $20{,}000$ & \textbf{1.08 / 1,851} & 3.46 / 579 & 5.40 / 370 \\
$B = 4$ & $40{,}000$ & \textbf{1.40 / 2,867} & 4.42 / 906 & 8.01 / 499 \\
$B = 8$ & $80{,}000$ & \textbf{1.48 / 5,410} & 6.85 / 1,167 & 11.41 / 701 \\
$B = 16$ & $160{,}000$ & \textbf{2.58 / 6,206} & 12.61 / 1,269 & 20.13 / 795 \\
$B = 32$ & $320{,}000$ & \textbf{3.46 / 9,261} & 22.79 / 1,404 & 36.42 / 879 \\
\bottomrule
\end{tabular}%
}
\vspace{-4pt}
\end{table}

\begin{table}[!htbp]
\centering
\caption{\textbf{Single-pose uniform query scaling on H100} (Mpts/s) across $N \in [10^4, 1.6\times 10^7]$ points.}
\label{tab:supp_h100_scaling_e1}
\label{tab:bvh_query_scaling}
\vspace{-4pt}
\footnotesize
\setlength{\tabcolsep}{4.0pt}
\renewcommand{\arraystretch}{1.08}
\resizebox{\columnwidth}{!}{%
\begin{tabular}{@{}lrrr@{}}
\toprule
\textbf{Query Count $N$} & \textbf{\rigsdf (\texttt{bf16})} & \textbf{\volsmpl-28} & \textbf{\texttt{Warp-BVH}} \\
\midrule
$N = 10{,}000$ & 20.1 & \textbf{21.0} & 5.1 \\
$N = 100{,}000$ & \textbf{126.9} & 115.3 & 35.8 \\
$N = 316{,}228$ & \textbf{177.2} & 148.8 & 39.8 \\
$N = 1{,}000{,}000$ & \textbf{237.8} & 168.4 & 47.6 \\
$N = 16{,}000{,}000$ & \textbf{264.3} & 180.8 & 50.3 \\
\bottomrule
\end{tabular}%
}
\vspace{-4pt}
\end{table}

\begin{table}[!htbp]
\centering
\caption{\textbf{GPU memory on H100.} \textbf{Persistent} reports the \textbf{per-pose cached state} kept between queries: the folded weights and biases of all $28$ part MLPs ($0.77\text{M}$ parameters) plus ${\sim}11\text{ KB}$ of pose and OBB state ($1.66\text{ MiB}$ in \texttt{bfloat16}, where the first and output layers stay in \texttt{fp32}, vs.\ $2.94\text{ MiB}$ in full \texttt{fp32}). Separately, the \textbf{shared one-time model and setup parameters} loaded once and shared across all characters and poses comprise $1.58\text{M}$ learned trunk + FiLM weights and $1.54\text{M}$ frozen precomputed rig, SVD, and OBB buffers ($3.13\text{M}$ floats total: $6.00\text{ MiB}$ in \texttt{bfloat16}/\texttt{fp16} or $11.92\text{ MiB}$ in \texttt{fp32}). \textbf{Query 1M} is the transient working memory of one $1\text{M}$-point uniform query.}
\label{tab:supp_h100_ablation}
\label{tab:supp_flops}
\label{tab:supp_obb_vram}
\label{tab:bvh_vram}
\vspace{-4pt}
\footnotesize
\setlength{\tabcolsep}{4.0pt}
\renewcommand{\arraystretch}{1.08}
\resizebox{\columnwidth}{!}{%
\begin{tabular}{@{}lrrr@{}}
\toprule
\textbf{Method} & \textbf{Params} & \textbf{Persistent (MiB)} & \textbf{Query 1M (MiB)} \\
\midrule
\rowcolor{gray!12}
\textbf{\rigsdf (\texttt{bfloat16})} & \textbf{1.58M} & 1.66 & 90.4 \\
\rigsdf (\texttt{fp32}) & 1.58M & 2.94 & 104.9 \\
\volsmpl-28 (\texttt{bfloat16}) & 3.96M & 1.75 & 115.8 \\
\texttt{Warp-BVH} (Rebuild) & n/a & 1.15 & \textbf{39.3} \\
\texttt{Warp-BVH} (Refit) & n/a & 4.97 & \textbf{39.3} \\
\bottomrule
\end{tabular}%
}
\vspace{-4pt}
\end{table}

\begin{figure}[!htbp]
\centering
\includegraphics[width=\columnwidth]{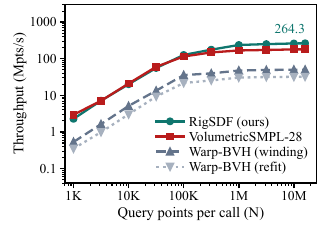}
\vspace{-12pt}
\caption{\textbf{Single-pose uniform query throughput on H100} across query counts (Tab.~\ref{tab:supp_h100_scaling_e1}). Multi-pose batch scaling ($B{=}1$ to $32$) is plotted in the main paper and listed alongside mesh-resolution scaling in Tab.~\ref{tab:perf_dynamic_scaling}.}
\label{fig:suppl_bvh_plots}
\label{fig:suppl_s11_bvh_distributions}
\label{fig:bvh_suites_e1_e3}
\label{fig:e1_crossover}
\vspace{-4pt}
\end{figure}

\subsection{Benchmark workloads and timing}
\label{sec:suppl_benchmark_protocol}
Benchmarks use an NVIDIA H100 SXM5 with \texttt{bfloat16} neural inference. Distance-only and distance-plus-gradient results are separate. The evaluation-probe mix is $65\%$ surface-jittered, $25\%$ seam-jittered, and $10\%$ uniform in a box enlarged by $12\text{ cm}$; uniform-box timing uses a distinct population. Shell and dynamic pose-update workloads represent contact queries, while uniform throughput measures broad-phase culling. Device preparation excludes host canonicalization and dispatch; single-pose end-to-end timing includes dispatch, but batched timing uses pre-staged poses and excludes it. Tables distinguish all-pose box occupancy from the timed pose. BVH baselines use the training-label sign test (\cref{sec:method_compilation}); pseudonormal signs can fail on self-intersecting meshes~\cite{baerentzen2005signed}.

In the subdivision sweep, neither method processes the subdivided mesh: \rigsdf{} is mesh-free at inference and \volsmpl{}-28 encodes its fixed native mesh. The small timing variation for \rigsdf{} reflects resampling points on subdivided triangles and changed box occupancy. Single-pose static timing uses the chunked kernel. Gradient-bearing shell workloads retain a smaller speed gain than distance-only queries. \volsmpl{}-28 recomputes padded boxes from posed meshes; its benchmark kernel culls by boxes, while its accuracy evaluation runs all part networks and gates their outputs.

\section{Downstream tasks and other skinned rigs}
\label{sec:suppl_apps}
\label{sec:suppl_apps_and_taxonomy}

\subsection{Grasping and self-penetration resolution}
\label{sec:supp_hoi_details}

\begin{table*}[t]
\centering
\caption{\textbf{Iterative depenetration on $1{,}000$ test poses (Panel A) and single-image monocular pose fitting with self-contact (Panel B).} \textbf{Panel A:} Starting from $512{,}000$ interior points ($512$ starts per pose across $1{,}000$ poses, $2$--$25\text{ mm}$ deep), \rigsdf resolves $95.0\%$ of trajectories with $3.5\%$ oscillation, compared with $73.7\%$ resolution and $46.7\%$ oscillation for \volsmpl-28. \textbf{Panel B:} On an in-the-wild monocular fit~\cite{bogo2016smplify,muller2021tuch} where a 2D keypoint reprojection term pushes the wrist $13.38\text{ mm}$ into the thigh ($5{,}031$ colliding vertices), adding a differentiable self-contact penalty on \rigsdf eliminates all penetrations ($0$ colliding vertices, $2.79\text{ mm}$ clearance) with a final 2D keypoint reprojection error of $0.98\text{ px}$ and $0.02\text{ mm}$ mean vertex drift outside the contact zone ($1.13\text{ mm}$ whole-body).}
\label{tab:hoi_depenetration_and_pose_fitting}
\vspace{-4pt}
\footnotesize
\setlength{\tabcolsep}{5.2pt}
\renewcommand{\arraystretch}{1.08}
\begin{tabular}{@{}lrrrrr@{}}
\toprule
\multicolumn{6}{@{}l}{\textbf{Panel A: Iterative Depenetration ($1{,}000$ Test Poses, $512$ Starts/Pose)}} \\
\midrule
\textbf{Method} & \textbf{Resolve (\%) $\uparrow$} & \textbf{Oscill.\ (\%) $\downarrow$} & \textbf{Stuck (\%) $\downarrow$} & \textbf{Final Pen.\ (mm) $\downarrow$} & \textbf{Overshoot (mm) $\downarrow$} \\
\midrule
\rowcolor{gray!12}
\textbf{\rigsdf (Ours)} & \textbf{95.0} & \textbf{3.5} & \textbf{1.1} & \textbf{0.248} & \textbf{0.236} \\
\volsmpl-28 & 73.7 & 46.7 & 18.0 & 0.881 & 0.789 \\
\bottomrule
\end{tabular}

\vspace{4pt}
\begin{tabular}{@{}lrrrr@{}}
\toprule
\multicolumn{5}{@{}l}{\textbf{Panel B: Monocular Pose Fitting with Self-Contact}} \\
\midrule
\textbf{Optimization Objective} & \textbf{Max Pen.\ (mm) $\downarrow$} & \textbf{Coll.\ Verts $\downarrow$} & \textbf{Clearance (mm)} & \textbf{Non-Contact / Whole-Body Drift (mm)} \\
\midrule
2D Keypoints + Pose Prior Only & 13.38 & $5{,}031$ & $-13.38$ & -- \\
\rowcolor{gray!12}
\textbf{+ \rigsdf Self-Contact Penalty} ($0.98\text{ px}$ 2D err.) & \textbf{0.00} & \textbf{0} & \textbf{+2.79} & $\mathbf{0.02}$ / $\mathbf{1.13}$ \\
\bottomrule
\end{tabular}
\vspace{-4pt}
\end{table*}

\begin{figure*}[t]
\centering
\includegraphics[width=\textwidth,height=0.34\textheight,keepaspectratio]{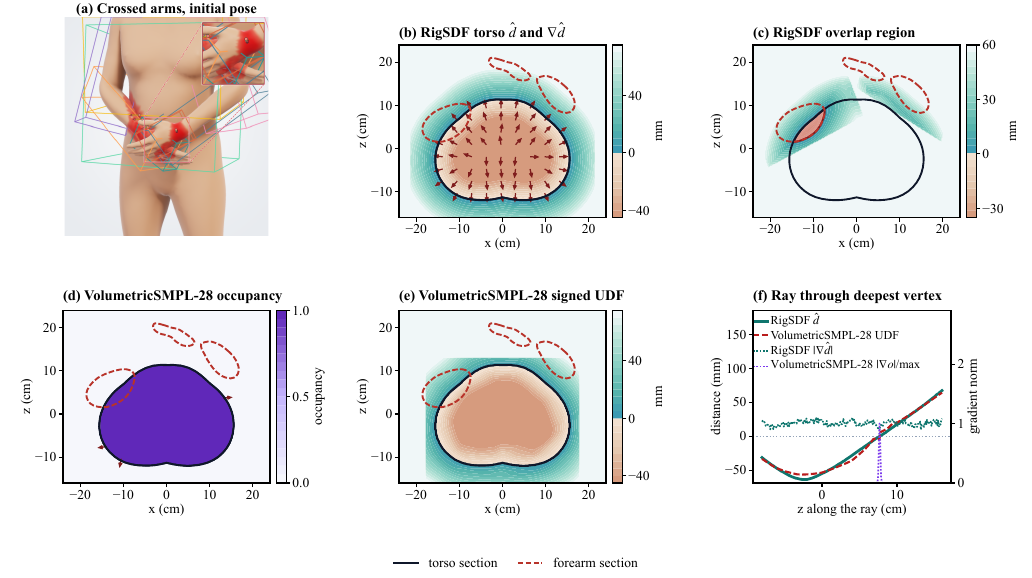}
\vspace{-6pt}
\caption{\textbf{Why vertex queries into a foreign part's field resolve deep crossings.} \textbf{(a)} Crossed arms at the initial pose, with penetrating vertices in red. \textbf{(b)} Cross-section of the \rigsdf torso field $\hat{d}$ and its gradient. \textbf{(c)} The overlap region between forearm and torso. \textbf{(d, e)} The occupancy and signed-UDF heads of \volsmpl{}-28. \textbf{(f)} Raw \rigsdf{} $|\nabla d|$ and separately normalized \volsmpl{} occupancy-gradient magnitude $|\nabla o|/\max$ along a ray; these curves are not directly comparable gradient-accuracy measures.}
\label{fig:suppl_selfpen}
\vspace{-4pt}
\end{figure*}

\paragraph{Hand-Object Grasping Protocol.}
In the main-paper grasping task (\cref{fig:hoi_contact}a--c; \texttt{video1\_\allowbreak grasping\_\allowbreak apple\_\allowbreak hammer.mp4}), a compliant right hand with $38$ control DoFs follows a synthetic $360$-frame schedule ($12.0\text{ s}$ at $30\text{ fps}$) based on one GRAB~\cite{taheri2020grab} frame each for \emph{Apple} and \emph{Hammer}. The hand closes, then tracks object-scale changes from $1.00$ to $0.65$, $1.35$, and back to $1.00$, with a prescribed shift of up to $1.5\text{ mm}$ before resting. Optimization queries only \rigsdf{}, without a mesh or BVH. Warm-started framewise Adam is followed by coupled spacetime refinement.

\begin{figure*}[t]
\centering
\includegraphics[width=\textwidth,height=0.28\textheight,keepaspectratio]{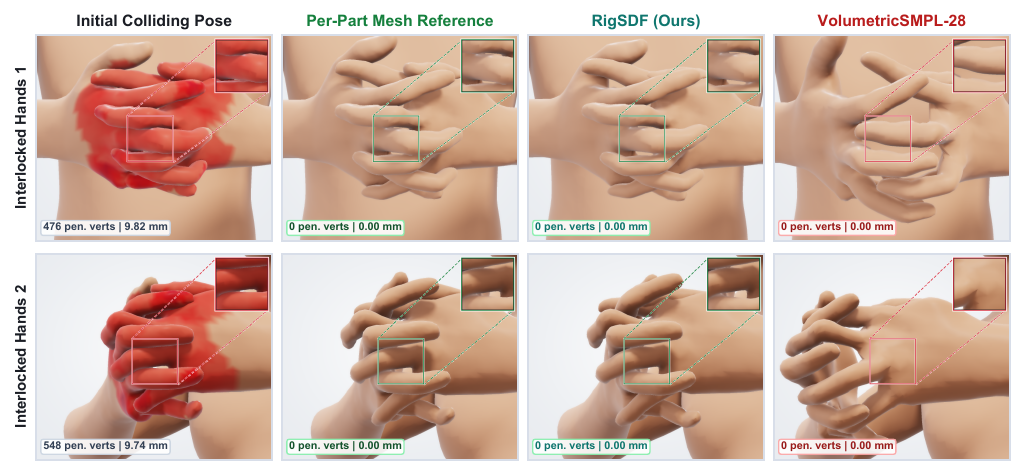}
\vspace{-6pt}
\caption{\textbf{Self-penetration resolution on two interlocked-hand poses.} The poses start with $476$ and $548$ penetrating vertices. Each row shows the input and results after $80$ Adam steps using the exact per-part mesh reference, \rigsdf{}, and \volsmpl{}-28. The exact-mesh reference and \rigsdf{} use the same $1.2\text{ mm}$ protective margin; \volsmpl{}-28 uses its official self-collision loss. All three methods clear the initial penetrations.}
\label{fig:supp_selfpen_gt_bvh}
\vspace{-6pt}
\end{figure*}

\begin{figure*}[t]
\centering
\includegraphics[width=\textwidth,height=0.33\textheight,keepaspectratio]{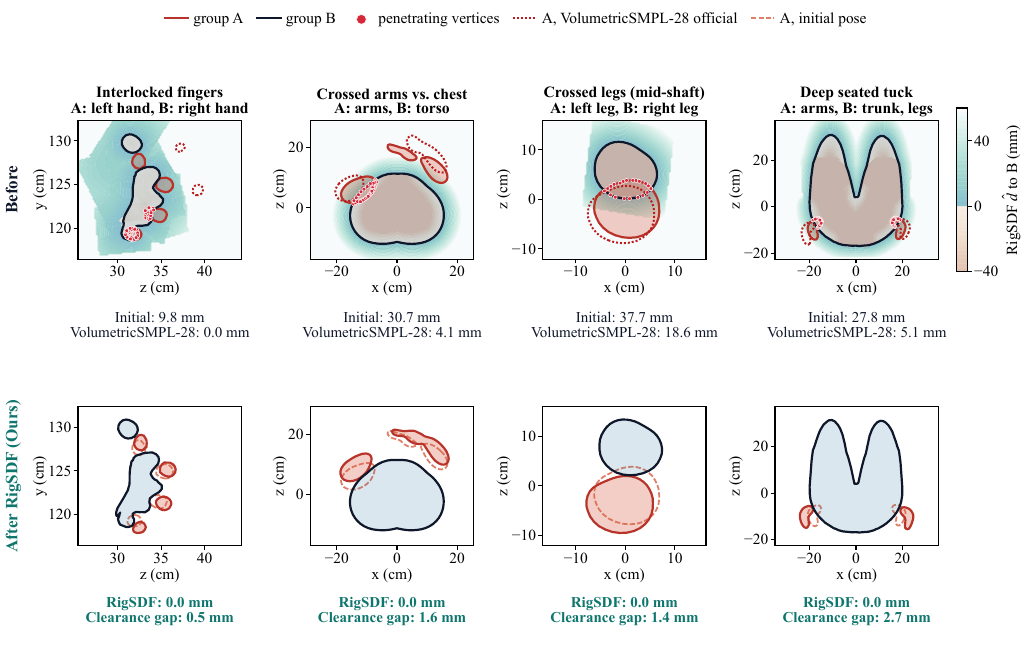}
\vspace{-6pt}
\caption{\textbf{Cross-sections through the colliding parts before and after optimization with \rigsdf{}} across four representative poses: interlocked fingers, deeply crossed arms, deeply crossed legs, and a deep seated tuck (\texttt{video4\_\allowbreak self\_\allowbreak penetration\_\allowbreak multi\_\allowbreak archetype.mp4} shows the $80$-step trajectories for the last three poses and one colliding CMU frame). The top row shows the initial pose over the \rigsdf distance to group B, and dotted contours mark where group A settles under \volsmpl{}-28's official self-collision loss~\cite{mihajlovic2025volumetricsmpl}. After optimization with \rigsdf{} (bottom row), the two groups end separated by a small margin without overlap.}
\label{fig:suppl_selfpen_slices}
\vspace{-6pt}
\end{figure*}

The 38 controls comprise five tendon curls, two bounded compliance rotations for each of 15 finger joints, and three palm translations. Minimum field distance drives a finite quadratic penetration penalty with $0.85\text{ mm}$ offset; a softmin ($\tau_g=1.5\text{ mm}$) attracts each digit toward a $0.80$--$0.90\text{ mm}$ gap. Control regularization and temporal acceleration and jerk terms smooth the trajectory.

An exact-mesh audit checks all $360$ frames in both directions (object in hand and hand in object). Mean penetration is $0.000/0.000\text{ mm}$ on \emph{Apple} and $0.002/0.031\text{ mm}$ on \emph{Hammer}; all six phase keyframes are at $0.00\text{ mm}$ for both. During grasp frames $75$--$359$, all digits stay within $3\text{ mm}$, with $93.0\%$ and $99.3\%$ of frames within $2\text{ mm}$ and mean per-digit clearance of $0.68$--$1.53\text{ mm}$ and $0.56$--$1.00\text{ mm}$ for Apple and Hammer, respectively.

Panel B of Tab.~\ref{tab:hoi_depenetration_and_pose_fitting} adds the monocular pose fit of the main paper~\cite{bogo2016smplify,muller2021tuch}. When optimized with 2D keypoints and the pose prior alone, the wrist is pushed $13.38\text{ mm}$ into the thigh ($5{,}031$ colliding vertices). Adding our self-contact penalty removes all penetrations ($2.79\text{ mm}$ clearance) at a final 2D keypoint error of $0.98\text{ px}$.

Unlike external colliders (grasping, cloth draping, and point depenetration), which query the blended field $d(\mathbf{x})$, self-contact between two parts of the same body tests source query points $\mathbf{v}_i(\boldsymbol{\theta})$ on colliding part $A$ directly against the pre-reduction target fields $\hat{d}_B(\mathbf{v}_i(\boldsymbol{\theta}); \boldsymbol{\beta}, \boldsymbol{\theta})$. Only non-adjacent parts $B \notin \mathcal{N}(A)$ outside the $1$-hop kinematic neighborhood of $A$ are queried. A point on part $A$'s surface has $|\hat{d}_A(\mathbf{v}_i)| \approx 0$, which would otherwise dominate the unsigned-distance softmin weights in Eq.~\eqref{eq:suppl_softmin_blend} and mask deep penetration into part $B$. Evaluating the target collider fields $\hat{d}_B$ is completely mesh-free, requiring no target mesh skinning, BVH rebuild, or PointNet encoding. The source query points on part $A$ can be any sparse set of bone-attached or LBS-skinned surface points evaluated only on the colliding source parts.

\paragraph{Self-Penetration Resolution.}

Table~\ref{tab:selfpen_summary}, Figs.~\ref{fig:suppl_selfpen}--\ref{fig:suppl_selfpen_slices}, and \texttt{video2\_\allowbreak interlocked\_\allowbreak fingers\_\allowbreak self\_\allowbreak penetration.mp4} and \texttt{video4\_\allowbreak self\_\allowbreak penetration\_\allowbreak multi\_\allowbreak archetype.mp4} evaluate gradient-based self-penetration resolution across $26$ colliding poses. The suite spans two interlocked-hand poses, $16$ parametric body-limb collisions (shallow contacts, deep interpenetrations, and limb crossings between box corners), and $8$ colliding CMU self-contact frames. Every pose is optimized for $80$ inertia-preconditioned Adam steps ($\text{lr} = 0.028$) on the joint rotations $\boldsymbol{\theta}$, and all metrics are audited on the exact posed mesh.

For \rigsdf{} and the exact per-part mesh collider reference (\textbf{Exact Mesh Collider}), the objective rewards clearance from non-adjacent target parts while tethering joint angles, joints, and vertices to the input pose.
\begin{equation}
\begin{aligned}
E(\boldsymbol{\theta}) &= \sum_{i}\sum_{B} a_{iB}\,\max\bigl(0,\, \varepsilon - \hat{d}_B(\mathbf{v}_i(\boldsymbol{\theta});\boldsymbol{\beta},\boldsymbol{\theta})\bigr)^2 \\[-2pt]
&\quad + \lambda_{\boldsymbol{\theta}}\|\boldsymbol{\theta}-\boldsymbol{\theta}_0\|^2 + \lambda_{J}\sum_{j\ge 1}\|\mathbf{J}_j(\boldsymbol{\theta})-\mathbf{J}_j(\boldsymbol{\theta}_0)\|^2 \\[-2pt]
&\quad + \frac{\lambda_{V}}{|\mathcal{V}|}\sum_{v}\|\mathbf{v}_v(\boldsymbol{\theta})-\mathbf{v}_v(\boldsymbol{\theta}_0)\|^2,
\end{aligned}
\label{eq:suppl_selfpen_obj}
\end{equation}
where $a_{iB} \in \{0,1\}$ is the $1$-hop non-adjacency mask ($B \notin \mathcal{N}(A(i))$), $\varepsilon = 1.2\text{ mm}$ is the protective contact margin on interlocked hands ($2.4\text{ mm}$ on full-body poses), and $\lambda_{\boldsymbol{\theta}} = 2\times 10^{-4}$, $\lambda_J = 0.015$, and $\lambda_V = 0.20$ weight the pose, joint, and vertex tethers, respectively. For \volsmpl{}-28, we evaluate the official self-collision loss~\cite{mihajlovic2025volumetricsmpl} from the released codebase using the same $28$-part non-adjacency mask and pose/joint/vertex tether terms (Tab.~\ref{tab:selfpen_summary}).

\begin{table}[!htbp]
\centering
\caption{\textbf{Self-penetration resolution across $26$ colliding poses} ($80$ Adam steps per pose, audited on the exact posed mesh). The exact per-part mesh collider (\textbf{Exact Mesh Collider}) and \textbf{\rigsdf{} (Ours)} minimize Eq.~\eqref{eq:suppl_selfpen_obj} with the same margin ($1.2\text{ mm}$ on interlocked hands, $2.4\text{ mm}$ on full-body poses). \textbf{\volsmpl{}-28} uses its official self-collision loss~\cite{mihajlovic2025volumetricsmpl}; its released implementation tests OBB corners and can miss mid-shaft limb crossings. \textbf{Verts}: penetrating vertices; \textbf{Depth}: mean / worst per-pose maximum depth; \textbf{Res.}: fully resolved poses ($0$ final vertices). On the $3$ unresolved CMU \texttt{13\_29} frames, \rigsdf{} leaves $1$--$2$ sub-millimeter vertices at $0.23$--$0.50\text{ mm}$ versus $11$--$15$ vertices at $5.03$--$8.20\text{ mm}$ for the exact mesh collider.}
\label{tab:selfpen_summary}
\vspace{-4pt}
\footnotesize
\setlength{\tabcolsep}{4.8pt}
\renewcommand{\arraystretch}{1.04}
\begin{tabular}{@{}lrrr@{}}
\toprule
\textbf{Method} & \textbf{Verts $\downarrow$} & \textbf{Depth (mm) $\downarrow$} & \textbf{Res.\ $\uparrow$} \\
\midrule
\multicolumn{4}{@{}l}{\textit{Interlocked hands ($2$ poses)}} \\
Initial pose & $512.0$ & $9.78$ / $9.82$ & -- \\
Exact Mesh Collider & $\mathbf{0.0}$ & $\mathbf{0.00}$ / $\mathbf{0.00}$ & $\mathbf{2/2}$ \\
\rigsdf{} (Ours) & $\mathbf{0.0}$ & $\mathbf{0.00}$ / $\mathbf{0.00}$ & $\mathbf{2/2}$ \\
\volsmpl{}-28 (official) & $\mathbf{0.0}$ & $\mathbf{0.00}$ / $\mathbf{0.00}$ & $\mathbf{2/2}$ \\
\midrule
\multicolumn{4}{@{}l}{\textit{Parametric body-limb collisions ($16$ poses)}} \\
Initial pose & $465.0$ & $24.14$ / $42.63$ & -- \\
Exact Mesh Collider & $0.8$ & $0.07$ / $0.93$ & $14/16$ \\
\rigsdf{} (Ours) & $\mathbf{0.2}$ & $\mathbf{0.01}$ / $\mathbf{0.12}$ & $\mathbf{15/16}$ \\
\volsmpl{}-28 (official) & $55.2$ & $6.96$ / $26.02$ & $4/16$ \\
\midrule
\multicolumn{4}{@{}l}{\textit{CMU self-contact frames ($8$ poses)}} \\
Initial pose & $186.4$ & $19.77$ / $27.88$ & -- \\
Exact Mesh Collider & $5.1$ & $2.43$ / $8.20$ & $\mathbf{5/8}$ \\
\rigsdf{} (Ours) & $\mathbf{0.5}$ & $\mathbf{0.12}$ / $\mathbf{0.50}$ & $\mathbf{5/8}$ \\
\volsmpl{}-28 (official) & $33.8$ & $7.46$ / $18.74$ & $3/8$ \\
\midrule
\multicolumn{4}{@{}l}{\textit{All $26$ poses}} \\
Initial pose & $382.9$ & $21.69$ / $42.63$ & -- \\
Exact Mesh Collider & $2.0$ & $0.79$ / $8.20$ & $21/26$ \\
\rowcolor{gray!12}
\rigsdf{} (Ours) & $\mathbf{0.3}$ & $\mathbf{0.04}$ / $\mathbf{0.50}$ & $\mathbf{22/26}$ \\
\volsmpl{}-28 (official) & $44.4$ & $6.58$ / $26.02$ & $9/26$ \\
\bottomrule
\end{tabular}
\vspace{-6pt}
\end{table}


\begin{table*}[t]
\centering
\caption{\textbf{Skinned rig assets, training configuration, and test-split reconstruction metrics across three topologies} trained from each rig asset alone (\texttt{HR-Body-64} humanoid, plus the Khronos \texttt{CesiumMan} biped and \texttt{Fox} quadruped~\cite{khronos_gltf_samples}). All three rigs use the same $7$-layer bone-local Scale FiLM MLP structure, Expectile-ALS part boxes, metric Fourier positional encoding, and softmin rim-penalized blending, with qualitative reconstructions in \cref{fig:cloth_multirig}a.}
\label{tab:multi_rig_generalization}
\label{tab:multi_rig}
\vspace{-4pt}
\footnotesize
\setlength{\tabcolsep}{3.8pt}
\renewcommand{\arraystretch}{1.10}
\resizebox{\textwidth}{!}{%
\begin{tabular}{@{}llrrlllrr@{}}
\toprule
\textbf{Rig} & \textbf{Category} & \textbf{$J$ / $P$} & \textbf{Faces} & \textbf{Correctives} & \textbf{Pose Sampling} & \textbf{Train / Val / Test} & \textbf{CD (mm) $\downarrow$} & \textbf{Near-MAE $\downarrow$} \\
\midrule
\rowcolor{gray!12}
\textbf{\texttt{HR-Body-64}} & \textbf{Human body + hands} & $\mathbf{64 / 28}$ & $\mathbf{63{,}496}$ & \textbf{$100\;\boldsymbol{\beta}$, $567$-D Pose (SVD-$96$)} & \textbf{$\text{P0.5}$--$\text{P99.5}$ Euler bounds} & $\mathbf{4\text{\textbf{M}} / 50^{\ddagger} / 1\text{\textbf{K}}\;\text{\textbf{CMU}}}$ & $\mathbf{0.508}$ & $\mathbf{0.517}$ \\
\texttt{CesiumMan}~\cite{khronos_gltf_samples} & glTF biped & $19 / 15$ & $4{,}672$ & 1-D scale ($k{=}0$) & Poses (Sec.~\ref{sec:suppl_compilation_posedirs_obbs}) & $10\text{K} / 1.25\text{K} / 1.25\text{K}$ & $0.434$ & $0.415$ \\
\texttt{Fox}~\cite{khronos_gltf_samples} & glTF quadruped & $24 / 20$ & $2{,}304$ & 1-D scale ($k{=}0$) & Poses (Sec.~\ref{sec:suppl_compilation_posedirs_obbs}) & $10\text{K} / 1.25\text{K} / 1.25\text{K}$ & $0.341$ & $0.412$ \\
\bottomrule
\end{tabular}%
}
\vspace{1pt}
\parbox{\textwidth}{\scriptsize Faces report the posed rig mesh for \texttt{HR-Body-64} and the processed mesh used offline to generate training distance labels for \texttt{CesiumMan} and \texttt{Fox}; the \texttt{Fox} mesh is subdivided $4\times$. $^\ddagger$Synthetic poses drawn with a separate seed and used only to monitor training. \textbf{CD} reports $256^3$ Marching Cubes Chamfer distance and \textbf{Near-MAE} reports off-surface mean absolute error ($|d_{\text{GT}}| < 50\text{ mm}$, in mm) on the test split.}
\vspace{-6pt}
\end{table*}

Across all $26$ poses, the table reports each method's residuals and resolved count: \rigsdf{} resolves $22/26$ and leaves at most $0.50\text{ mm}$ on the other four; the exact mesh collider resolves $21/26$, and \volsmpl{}-28 resolves $9/26$. Exact-mesh open part patches can leave residuals near a seal cap, where the closest point on the open skin is at a distant rim. On the two interlocked-hand poses (\cref{fig:supp_selfpen_gt_bvh}), all three methods clear the initial penetrations. Full 26-pose outcomes remain in Tab.~\ref{tab:selfpen_summary}.

\subsection{Cloth draping and secondary skinned rigs}
\label{sec:supp_cloth}
In the main-paper cloth task (\cref{fig:cloth_multirig}b; \texttt{video3\_cloth\_draping.mp4}), an unpinned mass-spring T-shirt with dihedral bending ($19{,}840$ vertices, $39{,}422$ faces) drapes under damped gravity from a $25\text{ mm}$ lift above the static body. The rollout has $45$ frames at $30\text{ fps}$, four substeps per frame, $\Delta t=1/120\text{ s}$, and $48$ step-limited Adam iterations per substep after brief zero-gravity pre-relaxation. \rigsdf{} is the sole body collider, queried from forward-kinematics bone transforms and 6D joint rotations without posing the body mesh at runtime. Contact uses a $5\text{ mm}$ offset and a local contact-plane approximation from the field at substep start; the solver also includes inertial, stretch, bending, and friction terms. The friction coefficient is $0.65$. Across the rollout, $91.4\%$ of part-vertex pairs fall outside the per-pose boxes ($2.40$ of $28$ parts active per cloth vertex).

The audit uses generalized winding numbers ($\text{GWN}>0.5$)~\cite{jacobson2013robust} and exact point-to-triangle distances on the initial state plus $45$ frames: $46$ states and $912{,}640$ cloth vertex states. No audited cloth vertex lies inside the mesh. Mean signed clearance is $27.79\text{ mm}$ ($19.77\text{ mm}$ within $50\text{ mm}$ of the body). Minimum shoulder-yoke clearance changes from $11.50$ to $4.14\text{ mm}$ on the mesh, and from $15.40$ to $4.63\text{ mm}$ on the learned field with the $5\text{ mm}$ offset. The video is half-speed and holds the final state.

Table~\ref{tab:multi_rig_generalization} summarizes rig structure, training configuration, and test reconstruction metrics for the \texttt{CesiumMan} biped and \texttt{Fox} quadruped~\cite{khronos_gltf_samples}. Their per-rig settings are in Table~\ref{tab:per_rig_hyperparams}, and qualitative reconstructions are in Fig.~\ref{fig:cloth_multirig}a. These results demonstrate application to other skinned rigs.

\endgroup
\end{document}